\documentclass[sigconf,nonacm,balance=false]{acmart}
\usepackage{xcolor}
\newif\ifcomment
\commentfalse
\ifcomment
\newcommand{\shirin}[1]{{\bf \textcolor{purple}{Shirin: #1}}}

\newcommand{\sadegh}[1]{{\bf \textcolor{blue}{Sadegh: #1}}}

\else
\newcommand{\shirin}[1]{}

\newcommand{\sadegh}[1]{}

\fi
\usepackage{caption}
\setcopyright{none}
\begin{document}

\title[Demographic-Preserving Face Obfuscation]{Demographic-Preserving Face Obfuscation via\texorpdfstring{\\}{ }Constrained Latent Editing}


\author{Seyyed Mohammad Sadegh Moosavi Khorzooghi}
\affiliation{%
  \institution{The University of Texas at Arlington}
  \city{}
  \state{}
  \country{}
}
\email{seyyedmohammads.moosavikhorzoog@mavs.uta.edu}

\author{Shirin Nilizadeh}
\affiliation{%
  \institution{The University of Texas at Arlington}
  \city{}
  \state{}
  \country{}
}
\email{shirin.nilizadeh@uta.edu}

\renewcommand{\shortauthors}{Moosavi Khorzooghi and Nilizadeh}

\begin{abstract}
Face obfuscation aims to prevent biometric re-identification while preserving the utility of facial imagery for downstream use. Prior methods have improved privacy and realism through adversarial perturbations, generative anonymization, and latent-space editing, but they typically treat demographic attributes as soft utility goals rather than explicit constraints. As a result, identity can be obscured while attributes that an application intends to retain, such as race or gender, drift unintentionally, undermining downstream use and subgroup-level analysis.
We present \textit{Demographic-Preserving Face Obfuscation}, a constrained latent-editing framework whose strictly projected updates preserve specified linear demographic latent scores during identity transformation. Given a face image, we first invert it into the latent space of a pretrained face generator. 
We then model protected attributes using learned linear latent boundaries and project candidate identity-changing edits into the nullspace of the stacked demographic directions. This restricts movement along the protected linear scores and is intended to reduce demographic drift while obfuscating identity. An optional vertical push is not nullspace-constrained and is reported separately as a privacy-strengthening variant.
We evaluate the method on a balanced RFW-derived development set and an identity-overlap-screened external BFW set using ArcFace, Face++, and Amazon Rekognition, and compare it with DeepPrivacy2, CIAGAN, and unconstrained StyleGAN layer inheritance. A representative configuration chosen from a boundary- and candidate-rule sensitivity sweep transfers closely in paired race, gender, and joint preservation. C3 also reduces repeated-release linkability substantially on both datasets, and its high rejection rate persists against a held-out linear verifier adapted over frozen ArcFace embeddings; neither test establishes unrestricted anonymity. DP2, CIAGAN, and StyleGAN expose different privacy--preservation trade-offs, while stronger C3 editing can narrow verifier-OSR gaps and widen race- and joint-preservation disparities. Relative to recognizer-only TPR/TNR baselines, subgroup OSR orderings show mostly weak or negative rank agreement for Face++ and mixed agreement for ArcFace. These findings motivate constraint-aware face obfuscation in which privacy, demographic stability, coverage, fairness, and residual linkability are reported together.
\end{abstract}


\maketitle

\section{Introduction}
\label{sec:introduction}

The widespread sharing of facial images on social media platforms, online services, and computer vision datasets has made visual data a central component of modern digital ecosystems. At the same time, advances in face recognition technologies enable reliable identification across images captured in different contexts, raising concerns about identity exposure, surveillance, and long-term linkability~\cite{Grother2019FRVT,Deng2019ArcFace}. To mitigate these risks, face obfuscation methods aim to transform images so that individuals cannot be re-identified by recognition systems or human observers~\cite{McPherson2016,Hukkelas2019DeepPrivacy,Maximov2020CIAGAN,Shan2020Fawkes}. However, obfuscation is not purely about removing identity: both humans and automated systems rely on facial imagery to convey meaningful non-identity information, such as expression, pose, and demographic attributes~\cite{Gross2006ModelBasedDeidentification,Maximov2020CIAGAN}. This creates a fundamental challenge for privacy-preserving vision systems: how to reduce identity disclosure while retaining the non-identity information required by the intended application.

Existing face obfuscation methods span a range of approaches, from simple image transformations to data-driven anonymization techniques. Traditional methods such as blurring, masking, and pixelation are easy to deploy but often degrade visual quality and remain vulnerable to modern recognition systems~\cite{Fan2019,Dufaux2006,McPherson2016}. More recent approaches either use adversarial perturbations to disrupt specific recognition models while preserving the image's visible appearance~\cite{Shan2020Fawkes,Cherepanova2021LowKey,Chandrasekaran2021FaceOff,Evtimov2021FoggySight}, or employ generative models to synthesize realistic anonymized faces that retain some non-identity structure~\cite{Hukkelas2019DeepPrivacy,Maximov2020CIAGAN,Hukkelas2023DeepPrivacy2}. These advances have improved the realism and practical viability of face obfuscation, but they largely treat preservation of non-identity attributes as a secondary objective, without explicit control over which attributes remain stable. Consequently, preservation may depend on the particular editing process, conditioning signal, or auxiliary identity, leading to unintended changes in attributes that an application may wish to retain.

A particularly important instance arises when selected demographic characteristics are intended to remain part of the visual representation. Unintended changes to apparent race or gender can misrepresent the depicted person or confound downstream subgroup analysis. Moreover, prior work has shown that privacy protection itself may not be uniformly distributed across demographic groups~\cite{Rosenberg2023FairnessObfuscation,Khorzooghi2026FairDeFace}. Evaluating privacy without accounting for whether selected demographic characteristics remain stable can therefore obscure subgroup-level differences and complicate interpretation of the observed privacy outcomes.

\paragraph{Application-dependent privacy objective}
Demographic preservation is not a universal privacy requirement; it is an application-dependent utility objective. It is appropriate when identity should be hidden but selected non-identity semantics should remain represented in the transformed image. Examples include social-media or journalistic imagery in which changing apparent demographics may misrepresent a depicted person, and research settings involving subgroup auditing, demographic statistics, expression analysis, gaze estimation, or behavior analysis, where demographic drift can distort downstream results. By contrast, if a demographic attribute is itself sensitive, suppression or redaction may be preferable. If the application requires only identity removal and demographic metadata, a redact-and-label strategy may also be more appropriate. We therefore target settings in which a transformed face remains part of the artifact and selected semantics are intended to remain visually available; we do not claim that demographic preservation is appropriate for every deployment.

To address this setting, we propose a \emph{constraint-based} formulation of face obfuscation in which selected demographic attributes are represented by learned latent-space boundaries and used as explicit constraints on identity-changing edits. Our approach leverages the structured latent representations of modern face generators, where semantically meaningful attributes can often be represented by approximately linear directions~\cite{Shen2020InterFaceGAN,Harkonen2020GANSpace,Karras2020StyleGAN2}. Given a real image, we embed it into the latent space of a pretrained generator, represent selected attributes such as race and gender using learned linear boundaries, and project candidate identity-changing directions into the joint nullspace of the corresponding boundary normals. Unlike prior StyleGAN-based de-identification based on latent-layer manipulation or inheritance, our contribution is to make selected semantic attributes explicit constraints on the identity-changing transformation. Strictly projected updates preserve the specified linear latent scores up to numerical precision and are intended to reduce image-domain demographic drift. Because the generator and downstream classifiers are nonlinear, however, preservation in generated images is evaluated empirically rather than guaranteed by construction. Race and gender serve as case studies; other attributes can be constrained when their latent directions or subspaces are sufficiently reliable and transferable.

Our evaluation therefore considers privacy and preservation jointly. Overall obfuscation success cannot by itself causally attribute subgroup differences to either the transformation or the recognizer. Because face recognizers themselves exhibit demographic disparities~\cite{Grother2019FRVT,Buolamwini2018GenderShades}, we measure demographic preservation, resistance to black-box and open-source verifiers, and subgroup disparities using equality-of-opportunity--based metrics~\cite{Hardt2016EO}. We further include recognizer-only baselines to provide descriptive context for subgroup privacy outcomes without assigning their cause from OSR alone. Beyond cross-photo verification, we evaluate repeated-release linkability and a limited held-out adaptive verifier to characterize residual identity information under stronger, but explicitly bounded, threat models.

This paper makes the following contributions:

\noindent(1)~\textbf{Demographic constraints as a design principle for face obfuscation.}
We identify \emph{unintended demographic drift} as an important failure mode when applications require selected characteristics, such as race and gender, to remain stable, and formulate their preservation as explicit editing constraints rather than soft utility objectives.

\noindent(2)~\textbf{Constraint-based latent editing via nullspace projection.}
We propose a framework that separates identity-changing directions from selected protected-attribute directions by projecting candidate edits into their joint nullspace. The resulting constraint applies to learned linear latent scores, while image-domain preservation is evaluated empirically.

\noindent(3)~\textbf{Comprehensive evaluation of privacy and subgroup disparities.}
We jointly assess demographic preservation, black-box and open-source verifier resistance, subgroup disparities, repeated-release linkability, and limited held-out adaptation, with recognizer-only baselines for contextualization.

\noindent(4)~\textbf{Empirical analysis of demographic drift in generative obfuscation.}
We show that unconstrained generative methods can inherit demographic traits from auxiliary identities or induce unintended attribute drift, revealing an under-characterized privacy--preservation trade-off in face obfuscation.

\noindent(5)~\textbf{Descriptive analysis of subgroup-level privacy outcomes.}
We use recognizer-only baselines to relate subgroup privacy outcomes to verifier behavior without causally attributing observed disparities to either the verifier or the obfuscation method.
\section{Related Work}
\label{sec:related-work}

\subsection{Face obfuscation and de-identification}

Face obfuscation methods can be broadly grouped into traditional redaction, adversarial perturbation, and generative anonymization. Traditional methods such as blurring, masking, pixelation, and $k$-same style averaging are simple to deploy, but they often degrade visual quality and may preserve enough structure for re-identification by modern recognition systems~\cite{Dufaux2006,Newton2005,McPherson2016,Fan2019}. These limitations have motivated learned obfuscation methods that aim to suppress identity while preserving realism and downstream utility.

Adversarial approaches protect against automated recognition systems by modifying the input so that a target recognizer fails. Fawkes protects users against unauthorized model training through image cloaking~\cite{Shan2020Fawkes}, while LowKey, Face-Off, and FoggySight study adversarial perturbations against recognition or lookup pipelines~\cite{Cherepanova2021LowKey,Chandrasekaran2021FaceOff,Evtimov2021FoggySight}. These methods can preserve much of the visible image, but their objective is primarily to disrupt machine recognition rather than to prevent human recognition or guarantee semantic consistency. Their effectiveness can also depend on the attacker model, recognition system, and deployment pipeline.

Generative anonymization instead modifies or replaces facial content using learned synthesis models. DeepPrivacy introduced conditional GAN-based face anonymization through inpainting~\cite{Hukkelas2019DeepPrivacy}. CIAGAN generates anonymous identities while preserving contextual information~\cite{Maximov2020CIAGAN}. DeepPrivacy2 adds full-body support~\cite{Hukkelas2023DeepPrivacy2}. More recent utility-aware anonymization methods emphasize realism and downstream usability~\cite{Meden2023ControllablePrivacy}. These methods substantially improve perceptual quality compared with traditional redaction, but they generally do not impose explicit constraints on protected demographic attributes. As a result, the generated face may preserve some attributes incidentally while drifting along others.

\subsection{Latent editing and semantic control}

StyleGAN and its successors have become central tools for high-fidelity face generation and editing because their latent spaces support meaningful semantic manipulation~\cite{Karras2019StyleGAN,Karras2020StyleGAN2,Karras2021StyleGAN3}. Prior work has shown that many facial attributes correspond to approximately linear directions or subspaces in latent representations. InterFaceGAN models semantic edits using linear boundaries~\cite{Shen2020InterFaceGAN}, while GANSpace discovers interpretable controls through principal directions~\cite{Harkonen2020GANSpace}. Applying these edits to real photographs requires inversion. Image2StyleGAN introduced optimization-based projection into StyleGAN latent space~\cite{Abdal2019Image2StyleGAN}, and encoder-based methods such as pSp and e4e improved the inversion--editability trade-off~\cite{Richardson2021pSp,Tov2021e4e}. Text-driven methods such as StyleCLIP further expand controllable face editing~\cite{Patashnik2021StyleCLIP}.

Most semantic editing work focuses on intentionally changing a target attribute. Our goal is the opposite: in applications that require selected attributes to remain stable while identity is changed, their drift should be explicitly constrained and measured. This motivates a constrained latent-space formulation. If protected attributes can be represented by learned boundary normals, then candidate identity edits can be projected away from those directions. In this sense, our work uses the geometry of latent editing not to modify race or gender, but to restrict identity-changing edits from traversing demographic subspaces.

\subsection{Utility-preserving obfuscation and demographic stability}

A growing body of work recognizes that obfuscation should not only conceal identity but also preserve useful facial or contextual information. StyleGAN-based de-identification has shown that style mixing can combine identity transformation with preservation of pose, expression, and visual realism~\cite{Khorzooghi2023StyleGANDeID}. Other generative anonymization methods also aim to preserve pose, background, expression, or task-relevant structure~\cite{Hukkelas2019DeepPrivacy,Maximov2020CIAGAN,Hukkelas2023DeepPrivacy2,Meden2023ControllablePrivacy}. However, utility is usually treated as a broad application-dependent objective. Protected demographic attributes may be evaluated after generation, but they are rarely represented by explicit latent-score constraints during transformation.

Unlike prior StyleGAN de-identification based on layer manipulation, our method represents selected semantic properties as explicit constraints on identity-changing edits and evaluates the resulting demographic and subgroup trade-offs. If preservation is measured only after obfuscation, the output may already have inherited attributes from an auxiliary identity or drifted along a demographic direction. We therefore constrain specified linear latent scores during editing and measure image-domain preservation afterward.

\paragraph{Preservation, suppression, and redaction}
These objectives should be distinguished. Redaction methods remove facial
information broadly; attribute-protection methods deliberately reduce the
predictability of sensitive facial attributes, as in Li et
al.~\cite{li2023privacy}; and generative identity-anonymization methods change
identity while seeking to retain visual realism or contextual utility. Our
objective is different: we change identity while limiting movement along
selected semantic proxy directions. A direct demographic-preservation
comparison with an attribute-suppression method would invert the meaning of
success---low preservation is desirable for suppression but undesirable for
our task. We therefore compare such work conceptually and reserve
quantitative preservation comparisons for methods that share the realistic
identity-obfuscation objective.
Redact-and-label is preferable when only identity removal and demographic
metadata are required; our setting assumes the transformed face remains useful.

\subsection{Fairness and demographic bias in privacy evaluation}

The fairness of face analysis systems has been extensively studied. Gender Shades revealed large intersectional disparities in commercial gender classification~\cite{Buolamwini2018GenderShades}, NIST FRVT documented demographic effects in face recognition at scale~\cite{Grother2019FRVT}, and datasets such as RFW, FairFace, and BFW support subgroup-level evaluation across race and gender~\cite{Wang2019RFW,Karkkainen2021FairFace,Robinson2023BFW}. These findings show that privacy evaluations relying on face recognizers or attribute classifiers must account for biases already present in the evaluation components.

Recent work has extended this concern to visual privacy protection. Rosenberg et al. showed that fairness patterns in obfuscation systems do not simply mirror face recognition bias~\cite{Rosenberg2023FairnessObfuscation}. FairDeFace broadened this perspective by auditing diverse obfuscation methods, threat models, and evaluation dimensions, including privacy, utility, and image quality~\cite{Khorzooghi2026FairDeFace}. This line of work motivates our recognizer-aware evaluation: subgroup obfuscation success should be interpreted alongside recognizer-only baselines, rather than treated as an isolated property of the obfuscation method. We use equality-of-opportunity-style metrics to summarize subgroup gaps in both verifier rejection and demographic preservation~\cite{Hardt2016EO}.

\subsection{Diffusion-based anonymization}

Diffusion models are increasingly explored for face anonymization because of their generative fidelity and flexible conditioning. StablePrivacy studies diffusion-based de-identification~\cite{Leibl2024StablePrivacy}, IDDiffuse uses dual conditioning to separate identity from non-identity information~\cite{Shaheryar2024IDDiffuse}, and recent work considers reversible or controllable diffusion-based anonymization~\cite{Labarbarie2025ReversibleAnon}. These methods represent an important direction for privacy-preserving generation.

Our contribution is complementary to this line of work. Diffusion models can improve synthesis quality and controllability, but high-quality generation alone does not guarantee demographic preservation. Without explicit constraints, any powerful editing or generation model can still alter protected attributes while changing identity. Our work focuses on the constraint principle itself: protected demographic directions should be modeled and excluded from the identity-changing update. Although we instantiate this idea with StyleGAN2 because of its well-studied latent geometry and available semantic boundaries, the same principle can inform future diffusion-based anonymization systems.

\section{Demographic-Preserving Edits with Projected Identity Change}
\label{sec:method}

\begin{figure*}[t]
    \centering
    \includegraphics[width=0.75\textwidth,trim=0 110 0 110,clip]{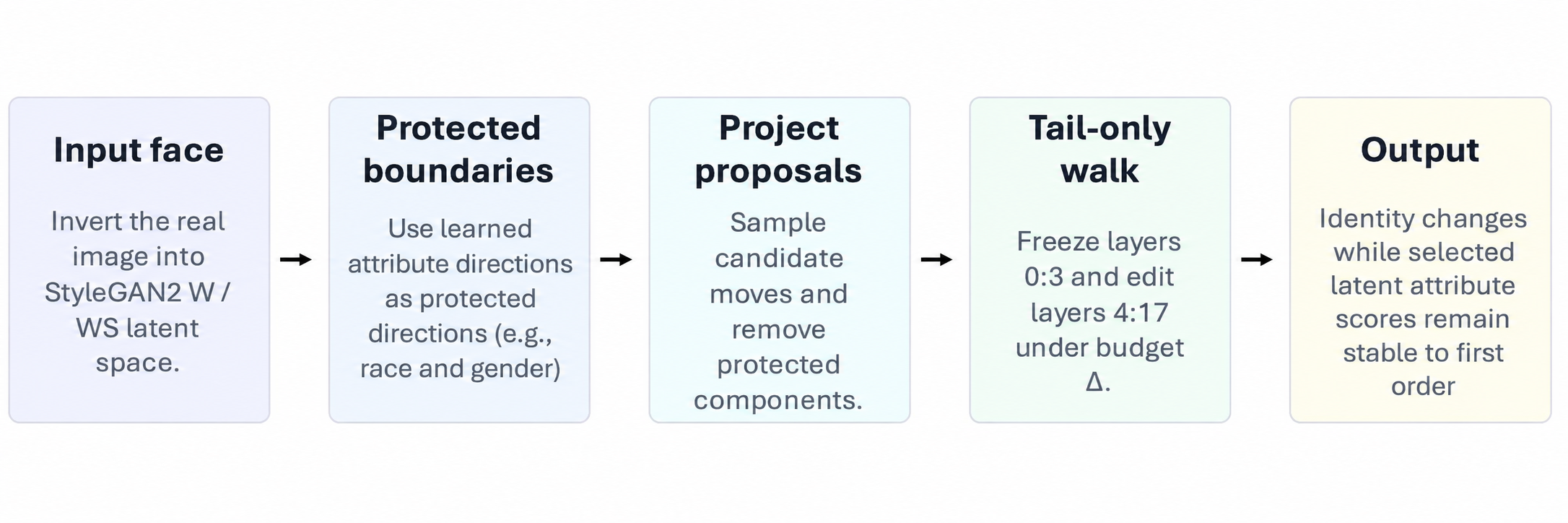}
    \caption{Overview of the proposed demographic-preserving obfuscation pipeline.
    A real face is inverted into StyleGAN2 latent space. Selected attribute
    boundaries define a protected subspace; race and gender are the attributes
    used in our experiments. Candidate identity-changing directions are
    projected away from the specified boundary normals, and a tail-only latent
    walk produces the edited image; image-domain preservation is evaluated
    empirically.}
    \label{fig:goal3-overview}
\end{figure*}

Figure~\ref{fig:goal3-overview} summarizes the proposed method. Given a real
face image, we first invert it into StyleGAN2 latent space~\cite{Karras2020StyleGAN2}.
We then represent protected demographic attributes, such as race and gender,
using learned linear boundaries and constrain the identity-changing update to
remain orthogonal to the corresponding boundary normals. For strictly projected
updates, the specified linear scores remain unchanged up to numerical precision;
demographic predictions in generated images are evaluated empirically.

\paragraph{Why use StyleGAN2 latent space?}
We use StyleGAN2 as the latent editing backbone because its \(W\) space provides a compact and semantically structured representation of face images, allowing us to learn approximate demographic boundaries and project identity-changing edits away from protected race and gender directions before synthesis~\cite{Shen2020InterFaceGAN,Harkonen2020GANSpace,Karras2020StyleGAN2}.
This property is central to the proposed method: if protected attributes can be
represented as latent directions, then candidate identity-changing edits can be
projected away from those directions. StyleGAN2 also provides high-quality face
synthesis and layer-wise style control, allowing us to edit selected synthesis
layers while preserving the coarse structure of the inverted face.

\paragraph{Latent representation}
We use StyleGAN2's single-\(W\) latent representation, where each face is
represented by one vector \(w \in \mathbb{R}^{512}\). All demographic boundaries
are learned and evaluated in this same \(W\) space. For synthesis and
layer-selective editing, we tile \(w\) to a per-layer WS tensor:
\begin{equation}
    ws_0 = [w,\ldots,w] \in \mathbb{R}^{18 \times 512}.
    \label{eq:ws-tiling}
\end{equation}
This tiling is used only to control which synthesis layers are edited; the
demographic boundaries are not learned in \(W^+\).

\paragraph{Protected attribute boundaries}
For each protected attribute \(a\), we use a linear boundary score:
\begin{equation}
    s_a(w) = u_a^\top w + b_a,
    \label{eq:attribute-score}
\end{equation}
where \(u_a \in \mathbb{R}^{512}\) is the boundary normal and \(b_a\) is the
bias term. Stacking the protected directions gives
\begin{equation}
    U = [u_{a_1}, \ldots, u_{a_m}] \in \mathbb{R}^{512 \times m}.
    \label{eq:stacked-boundaries}
\end{equation}

\begin{figure}[t]
    \centering
    \includegraphics[width=\columnwidth]{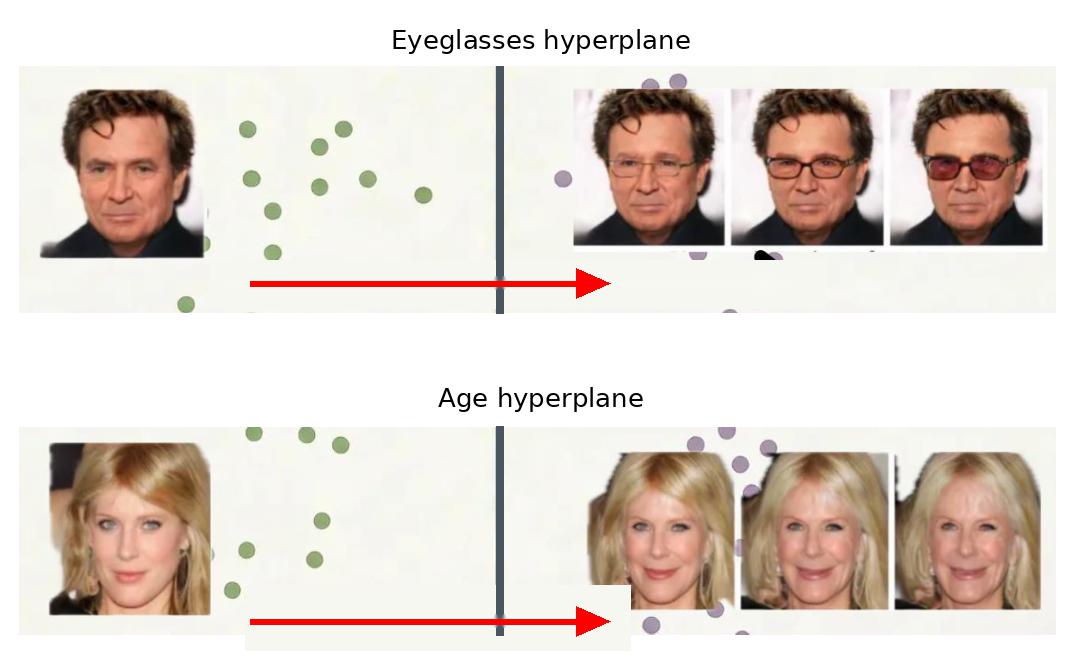}
    \caption{InterfaceGAN-style latent editing intuition. Prior hyperplane-based
    editing methods change an attribute by moving along the normal direction of
    the corresponding semantic boundary. Our goal is the opposite: for protected
    attributes such as race and gender, the edit should avoid first-order
    movement along those boundary normals; preservation in the generated image
    is evaluated empirically.}
    \label{fig:interfacegan-intuition}
\end{figure}

\paragraph{From attribute editing to attribute preservation}
Figure~\ref{fig:interfacegan-intuition} shows the geometric intuition behind
our method. In InterfaceGAN-style editing, a semantic attribute is modified by
moving across its boundary, in the direction of the boundary normal~\cite{Shen2020InterFaceGAN}.
In contrast, we treat selected attributes, race and gender in our experiments, as protected attributes whose learned latent scores should remain stable during obfuscation.
Therefore, instead of moving along protected normals,
we remove those components from a candidate identity-changing direction. This
keeps the edit parallel to the protected boundaries and preserves the
corresponding learned linear boundary scores to first order.

To preserve the selected linear boundary scores during editing, an update direction
\(\Delta w\) should satisfy
\begin{equation}
    U^\top \Delta w = \mathbf{0}.
    \label{eq:protected-constraint}
\end{equation}
Thus, candidate identity-changing directions are projected into the nullspace
of the protected directions.

\paragraph{Nullspace projection}
Given a proposal direction \(v\), we compute the projected direction as
\begin{equation}
    d = P_\perp v,
    \qquad
    P_\perp = I - U(U^\top U)^{\dagger}U^\top,
    \label{eq:nullspace-projection}
\end{equation}
where \((\cdot)^\dagger\) denotes the pseudoinverse. For numerical stability, we
use a thin QR factorization \(U=QR\), with orthonormal \(Q\), and compute
\begin{equation}
    d = v - Q(Q^\top v).
    \label{eq:qr-projection}
\end{equation}
The projection removes the component that changes the specified linear scores,
leaving them unchanged up to numerical precision for a strictly projected
update. This algebraic property does not guarantee image-domain preservation
after nonlinear synthesis. A full derivation appears in
Appendix~\ref{app:nullspace_derivation}.

\paragraph{Scope beyond race and gender}
Race and gender are case studies rather than method-specific requirements. In
principle, the protected matrix can include directions or low-dimensional
subspaces for age, pose, expression, eyeglasses, or another semantic
attribute. Such an extension is justified only when three conditions hold:
(i) the attribute has a sufficiently reliable latent representation;
(ii) that representation transfers from its training distribution to inverted
real photographs; and
(iii) it is sufficiently separable from useful identity-changing directions
that projection leaves a nontrivial editing subspace. If these conditions
fail, adding the attribute may provide only nominal preservation or may remove
so much of the feasible identity-editing space that privacy degrades. The
framework is therefore general in formulation but conditional in practical
scope.

\paragraph{Tail-only protected walk}
Following StyleGAN's coarse-to-fine organization, we freeze coarse layers
\(0{:}3\), intended to retain pose, layout, and broad facial structure, and
edit only tail layers \(4{:}17\), which provide flexibility for identity
alteration~\cite{Karras2019StyleGAN,Karras2020StyleGAN2}. This fixed split is
a design choice and is not claimed to be an optimized layer cutoff. Each protected boundary normal \(u_a\) is lifted to the editable
tail by tiling it across layers \(4{:}17\) and flattening:
\begin{equation}
    \tilde{u}_a =
    \mathrm{vec}([u_a,\ldots,u_a])
    \in \mathbb{R}^{14 \cdot 512}.
    \label{eq:tail-boundary}
\end{equation}
Stacking the lifted normals gives
\(\tilde{U}=[\tilde{u}_{a_1},\ldots,\tilde{u}_{a_m}]\). The same projection in
Eq.~\eqref{eq:nullspace-projection} is then computed in this tail space.

For each image, we sample \(K\) Gaussian proposal directions \(v_k\), project
them, and normalize:
\begin{equation}
    d_k =
    \frac{P_\perp v_k}{\lVert P_\perp v_k \rVert_2},
    \qquad k=1,\ldots,K.
    \label{eq:sampled-directions}
\end{equation}
We then apply a \(T\)-step latent walk with total movement budget \(\Delta\):
\begin{equation}
    ws^{(k)}_{t+1}[4{:}17]
    =
    ws^{(k)}_{t}[4{:}17]
    +
    \frac{\Delta}{T}\,\mathrm{unvec}(d_k),
    \label{eq:tail-walk}
\end{equation}
while keeping the coarse layers fixed:
\begin{equation}
    ws^{(k)}_{t}[0{:}3] = ws_0[0{:}3].
    \label{eq:frozen-coarse}
\end{equation}
Unless otherwise stated, we use \(K=6\), freeze layers \(0{:}3\), edit layers
\(4{:}17\), and set \(T=64\).

\paragraph{Privacy-strengthening vertical push}
In some variants, we add a short pre-step along a selected race boundary before
the projected walk. Let \(\tilde{u}_r\) be the lifted race normal and
\(\hat{u}_r = \tilde{u}_r / \lVert \tilde{u}_r \rVert_2\). We first update the
tail layers as
\begin{equation}
    ws'[4{:}17]
    =
    ws_0[4{:}17]
    +
    \beta \sigma_r \hat{u}_r,
    \label{eq:vpush}
\end{equation}
where \(\beta\) controls the vertical-push magnitude and
\(\sigma_r \in \{-1,+1\}\) is chosen to move the latent farther from the race
boundary on its current side. We then run the projected nullspace walk from
\(ws'\). This variant increases identity separation and boundary margin, but
because the pre-step is not projected into the protected nullspace, its
effect on demographic preservation is evaluated empirically.

\section{Method Implementation}
\label{sec:method-implementation}

\subsection{Dataset Selection and Demographic Annotation}
\label{subsec:dataset-selection}

We construct a balanced evaluation subset with sufficient identity coverage per
race--gender group. We use RFW as the base dataset because it provides race
labels and stronger identity coverage than lower-quality
alternatives~\cite{Wang2019RFW}. Since RFW does not provide gender annotations,
we infer gender using an external classifier trained on
FairFace~\cite{Karkkainen2021FairFace} and retain only high-confidence
predictions. We then apply a strict quality-control pipeline to select sharp,
detectable, unobstructed, and well-centered faces. The resulting subset
contains 100 identities per race--gender group, with two images per identity.
We manually checked all 1,600 retained images and found no apparent
discrepancies between the operational binary gender labels and visible
presentation; these labels do not represent self-identified gender. Full
curation details and filtering thresholds are provided in
Appendix~\ref{app:data_curation}.

\paragraph{RFW subset rationale and down-sampling}
RFW~\cite{Wang2019RFW} is particularly suitable for our threat model because it
provides race annotations and multiple photographs per identity. The latter is
necessary for cross-photo verification, in which an attacker compares an
obfuscated image with a different gallery or social-media photograph of the
same person. After gender-confidence and image-quality filtering, we retain
only identities with at least two eligible images. We then impose the same
quota of 100 identities per race--gender group and use two images per identity,
producing 800 identities and 1,600 images. The fixed quota prevents larger
source groups from dominating aggregate results and gives every subgroup equal
weight in macro averages. It also makes the reported results conditional on
successful detection, quality filtering, alignment, and inversion; they need
not generalize to low-quality, occluded, extreme-pose, or otherwise
non-invertible RFW images.

\paragraph{External BFW cohort}
BFW contains 20,000 images of 800 identities across eight race--gender
groups~\cite{Robinson2023BFW}. After detection, alignment, inversion,
demographic-consistency filtering, and human reconstruction review, we retain
two images for 82 identities per group (656 identities); the overlap audit
below excludes 25 identities, leaving 631 identities and 1,262 images for
external evaluation. BFW is not used for method or threshold selection; full
construction and attrition details appear in
Appendix~\ref{app:bfw-construction}.

\subsection{StyleGAN2 Inversion and Demographic Consistency Filtering}
\label{subsec:stylegan-inversion}

Each curated image is inverted into StyleGAN2-FFHQ using single-\(W\) inversion.
We optimize a single latent vector \(w \in \mathbb{R}^{512}\), broadcast it
across synthesis layers, and jointly optimize generator noise buffers using a
perceptual reconstruction objective with noise regularization. We use 3000
optimization steps per image.

Before editing, we manually compared each rendered Subset100 reconstruction
with its source. If insufficiently similar, we optimized its latent for 1,000
more steps; if still inadequate, we substituted the inversion of another
photograph of the same identity after it passed the same visual check. 
For these unlogged fallback cases, correspondence is therefore maintained at the identity level rather than the exact source-photograph level. 
We did
not log intervention counts or compute an unedited-reconstruction verifier
baseline, so source--obfuscated results combine inversion and editing effects.

\subsection{Learning and Validating Demographic Boundaries}
\label{subsec:boundary-learning}

\begin{figure*}[t]
    \centering
    \includegraphics[width=0.78\textwidth]{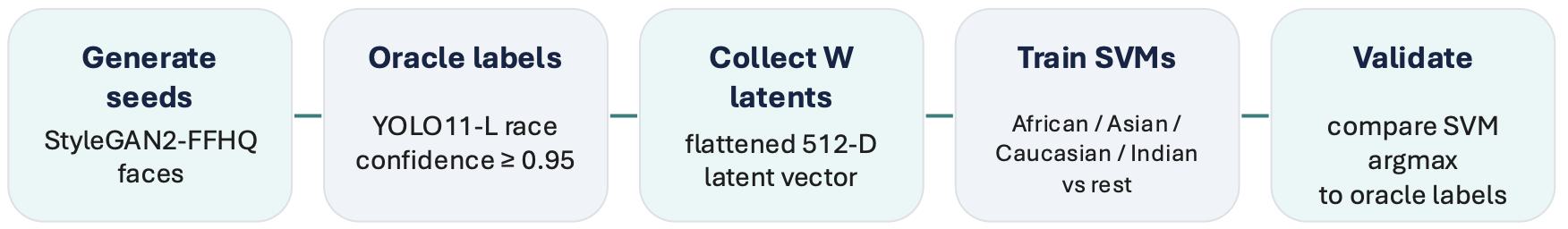}
    \caption{YOLO-guided race boundary training. StyleGAN2-FFHQ seeds are
    generated, labeled with a high-confidence race oracle, filtered, and used to
    train one-vs-rest linear SVMs in \(W\) space.}
    \label{fig:boundary-training}
\end{figure*}

We learn race boundaries in StyleGAN2 \(W\) through high-confidence YOLO-guided
seed mining. We generate StyleGAN2-FFHQ seeds, assign four-way race labels with
a YOLO-family classifier~\cite{Redmon2016YOLO,Jocher2023YOLO}, retain
high-confidence samples, and train one-vs-rest SVMs for African, Asian,
Caucasian, and Indian classes. Their normals define the protected directions;
this taxonomy is used throughout.

To reduce noise in the protected directions, we mine boundary-training samples
only from high-confidence oracle predictions. A generated seed is retained only
when the race classifier's top-1 confidence exceeds
\(\tau_{\mathrm{conf}}=0.95\). We first collect an initial high-confidence pool
for each race and then train preliminary one-vs-rest SVMs in \(W\) space. During
continued mining, these SVMs are used as a gate: seeds that are confidently
assigned to already saturated race pools can be skipped, while ambiguous seeds
or seeds likely to belong to underrepresented pools are sent to the YOLO oracle.
This makes the mining process more efficient while keeping the retained latent
samples tied to the same race taxonomy used in evaluation.

The resulting boundaries are not treated as perfect demographic classifiers. Rather, they are approximate semantic directions whose components can be removed from candidate identity-changing edits. Nullspace projection preserves the specified linear scores up to numerical precision, whereas the generator and downstream demographic classifiers are nonlinear. We therefore evaluate each candidate boundary on the balanced Subset100 latent set before using it for editing, checking its orientation, sign, and separation quality on the evaluation distribution. The selected \texttt{race\_black\_svm} direction achieves 84\% one-vs-rest accuracy, compared with 63--73\% for the other SVM race directions, while the gender boundary achieves 77\%. We use these measurements as evidence of boundary orientation and separation rather than as ground-truth demographic classification accuracy. Complete boundary results are reported in Appendix~\ref{app:subset100_boundary_eval}, and the full seed-mining procedure is described in Appendix~\ref{app:race_boundary_mining}.

\subsection{Generation of Edited Evaluation Sets}
\label{subsec:edited-datasets}

We apply the proposed editor to the retained Subset100 and BFW images to
generate matched collections of obfuscated outputs for the evaluations in
Section~\ref{sec:evaluation}. Each edited output collection is generated from
the same inverted single-\(W\) latents and retains the source dataset's
demographic-group, identity, and image-path structure. We evaluate two
protected-set regimes: (i) gender plus one selected one-vs-rest race boundary,
and (ii) gender plus all race boundaries from a boundary family. For each image
and protected-set regime, we sample deterministic candidate directions using a
seed derived from the image path. The same candidate directions are reused
across movement budgets so that differences across output collections reflect
edit settings rather than random sampling.

We vary the race boundary family, protected-set regime, candidate index,
movement budget \(\Delta\), and vertical-push magnitude \(\beta\). In the main
experiments, the selected representative setting uses
\(\mathcal{A}=\{\text{gender},\text{race\_black\_svm}\}\), with six
deterministic candidate proposals per image. A candidate index therefore
selects the same path-seeded proposal rule across images; it does not denote a
single global latent direction. Additional edited-output construction details
are provided in Appendix~\ref{app:edited_dataset_construction}.

\paragraph{Development and external protocol}
On the RFW-derived Subset100, we compare protected-boundary families and
candidate-index rules to assess robustness, not seek a unique optimum.
Because their aggregate privacy--preservation behavior is similar, we retain
the \texttt{race\_black\_\allowbreak svm} boundary family and C3, the third
deterministic projected proposal per image, as a balanced representative for
compact reporting; the method is not tied to C3. Before examining BFW results,
we freeze the StyleGAN2-FFHQ weights, single-\(W\) inversion, \(K=6\), layers
\(0{:}3\) (frozen) and \(4{:}17\) (edited), \(T=64\), the protected set and
boundary family, C3 path-seeded proposal rule, movement budgets and
vertical-push setting, demographic classifiers, cross-photo pairing, ArcFace
threshold 0.69, and Rekognition threshold 80. The operating points are
\(\Delta\in\{28,32\}\) and \(\Delta=32\) with vertical push \(\beta=4\).

For the overlap audit, 655 of the initial 656 BFW identities have ArcFace
source centroids, yielding 524,000 Subset100--BFW comparisons. We manually
review all 37 candidates above cosine similarity 0.60 and exclude 25 identities
associated with confirmed or uncertain matches. The sole retained identity
without an audit centroid is assigned to validation; all held-out test
identities are screened. We therefore describe BFW as overlap-screened rather
than guarantee identity disjointness.

\subsection{Layer-Inheritance StyleMix Baseline}
\label{subsec:stylemix-baseline}

We compare the proposed demographic-preserving edits against an optimization-free
StyleGAN layer-inheritance baseline. Given an inverted subject latent \(w\), we
tile it to \(ws_{\mathrm{orig}}\). For each image, we also generate a deterministic
seed identity from a path-derived random seed and obtain \(ws_{\mathrm{seed}}\).
For \(K \in \{2,3,4,5\}\), the baseline keeps layers \(0{:}K\) from the subject
and replaces layers \(K+1{:}17\) with the seed identity:
\begin{equation}
    \mathrm{Mix}_K(ws_{\mathrm{orig}}, ws_{\mathrm{seed}})[\ell]
    =
    \begin{cases}
    ws_{\mathrm{orig}}[\ell], & \ell \le K,\\
    ws_{\mathrm{seed}}[\ell], & \ell > K.
    \end{cases}
    \label{eq:stylemix}
\end{equation}
This baseline follows the StyleGAN-as-de-identification protocol and does not
enforce demographic constraints. It provides a contextual unconstrained
generative baseline, not a controlled ablation that isolates the projection:
layer inheritance changes both the latent construction and the editing
operation. Additional baseline-construction details are provided in
Appendix~\ref{app:stylemix_baseline}.

\section{Evaluation Protocol}
\label{sec:evaluation}

\begin{figure*}[h]
    \centering
    \includegraphics[width=0.78\textwidth]{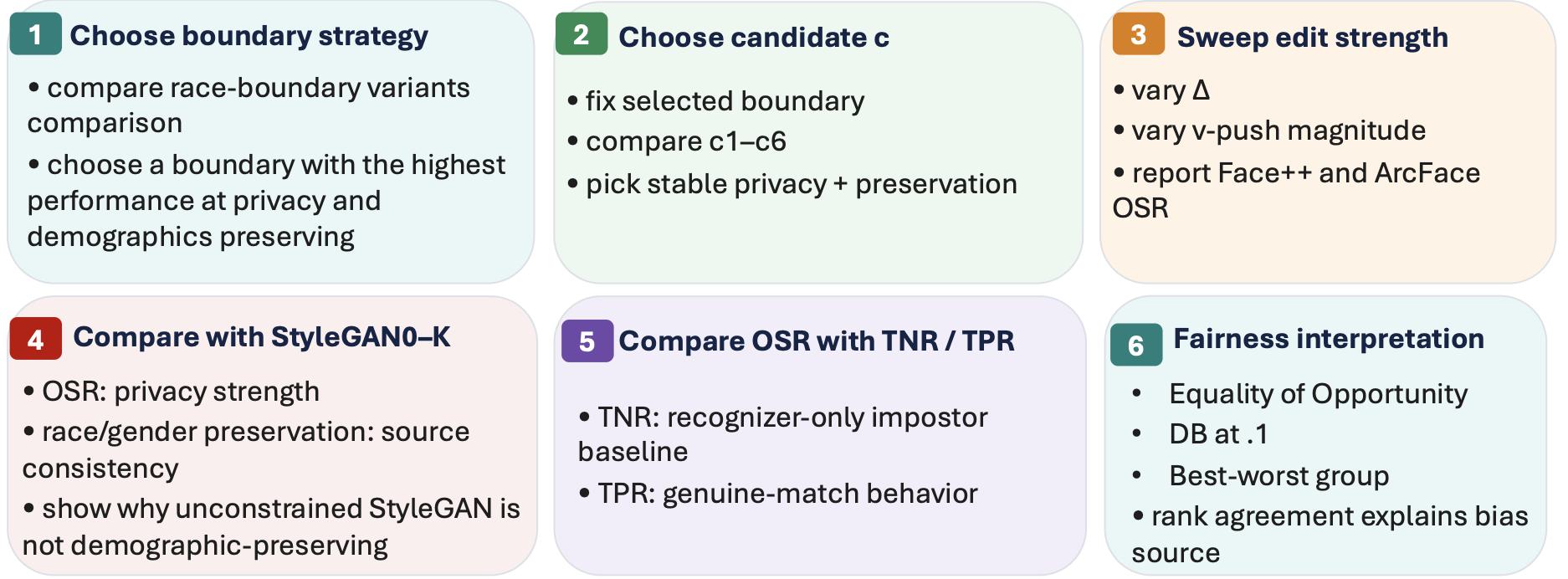}
    \caption{Evaluation flow. Subset100 is used for protected-boundary and
    deterministic candidate-rule robustness screening; the representative C3
    rule and operating points are then frozen for overlap-screened BFW.}
    \label{fig:results-framework}
\end{figure*}

We evaluate each obfuscation pipeline along three core axes: demographic preservation, resistance to face verification, and subgroup fairness. We additionally evaluate residual identity risk under repeated releases and a limited adaptive verifier.

\paragraph{Threat model}
We study biometric linkage through the transformed face: an adversary compares
it with another photograph, with additional repeated-release and limited
frozen-backbone adaptive tests. We do not establish whole-image anonymity or
address non-face cues (clothing, body, background, or context), human recognition,
open-set identification, or end-to-end adaptive retraining.

\subsection{Attribute Preservation}
\label{subsec:attribute-preservation}

Race preservation is measured with a four-way YOLO-based classifier whose
African, Asian, Caucasian, and Indian outputs map to the datasets' Black, Asian,
White, and Indian labels, respectively~\cite{Redmon2016YOLO,Jocher2023YOLO};
gender is measured with the FairFace-based classifier used during subset
construction~\cite{Karkkainen2021FairFace}. For each original--edited pair, we
record agreement of the two race predictions, the two gender predictions, and
both predictions jointly. These paired agreements are the primary preservation
metrics. Agreement with the source folder label is reported only as a secondary
diagnostic because the original-image prediction need not equal that label. We
report rates overall and for the eight race--gender subgroups: AF, AM, BF, BM,
IF, IM, WF, and WM.

The constraints apply to specified linear latent scores, whereas the generator
and race classifier are nonlinear. Therefore, we evaluate each boundary strategy
on the same full edited-image set rather than assuming that a boundary with good
latent-space separation automatically yields the best image-domain preservation.

\subsection{Resistance to Face Verification}
\label{subsec:verification-privacy}

Let \(f\) denote a face verifier. For Face++, we use the API confidence score
and a fixed global threshold \(\tau_{\mathrm{conf}}=70\). Verification-obfuscation
success is defined as rejection:
\begin{equation}
    \mathrm{succ}(I_1,I_2;\tau_{\mathrm{conf}})
    =
    \mathbb{1}
    \left[
    \mathrm{conf}(I_1,I_2) < \tau_{\mathrm{conf}}
    \right].
    \label{eq:facepp-success}
\end{equation}
For each demographic group \(G\), the obfuscation success rate is
\begin{equation}
\begin{split}
    \mathrm{OSR}_{f\circ g}(\tau_{\mathrm{conf}} \mid G)
    =
    \mathbb{E}\big[
    &\mathrm{succ}(\tilde{I}, I^{\mathrm{ref}};\tau_{\mathrm{conf}})
    \,\big|\,
    \tilde{I} \in g(G), \\
    &I^{\mathrm{ref}} \in G,\,
    \mathrm{id}(\tilde{I})=\mathrm{id}(I^{\mathrm{ref}})
    \big],
\end{split}
    \label{eq:osr}
\end{equation}
where \(I^{\mathrm{ref}}\) is a different image of the same identity. Higher
OSR indicates stronger resistance to the evaluated verifier at this threshold.

We repeat the same protocol with DeepFace's ArcFace backend~\cite{Deng2019ArcFace,Serengil2020DeepFace}.
ArcFace returns a cosine distance, where smaller values indicate higher
similarity. At threshold \(\tau=0.69\), the verifier accepts a pair as the same
identity if \(d < \tau\) and rejects it otherwise. Thus, \(d > \tau\) is counted
as OSR for genuine obfuscated-vs-reference pairs and as TNR for impostor pairs.
Face++ collection and logging details are provided in Appendix~\ref{app:facepp_collection}.

As an independent commercial check, we also evaluate Amazon Rekognition's
\texttt{CompareFaces} operation. We request all available similarity scores by
setting the API similarity threshold to zero and use
\texttt{QualityFilter=NONE}. The primary analysis then applies $T=80$ offline,
the documented default \texttt{CompareFaces} threshold
\cite{AWSCompareFaces,AWSSimilarityThresholds}; the same threshold is used for
both datasets and every method. We count a genuine obfuscated--reference pair
as successfully obfuscated when its similarity is below $T$. The threshold is
not calibrated on our datasets and is not presented as F1-optimal or suitable
for high-stakes deployment. API errors and missing outputs are excluded from
conditional OSR but are retained in valid-coverage and conservative-yield
summaries.


\subsection{Repeated-Release Linkability}
\label{subsec:linkability}
The primary protocol compares an obfuscated image with a different clean source
photograph. For repeated-release linkability, we instead compare the two distinct
source photographs after each is transformed once by the deterministic path-seeded
rule. This is cross-photo linkability, not repeated randomized releases of one
photograph. At the fixed ArcFace threshold of 0.69, we report linkability,
coverage, AUC, and equal-error rate (EER), using within-demographic cross-identity
pairs as impostors; lower linkability and AUC closer to 0.5 indicate less residual
identity signal.

\subsection{Limited Adaptive Verification}
\label{subsec:adaptive}
We also evaluate a limited adaptive verifier on the overlap-screened BFW cohort.
Within each demographic group, identities are deterministically assigned to
train, validation, and test splits with 45, 15, and 15 identities, respectively;
no identity appears in more than one split. ArcFace remains frozen, and an
$\ell_2$-regularized logistic head is trained on squared differences between
normalized embeddings. Regularization is selected on validation identities. For
both adaptive and frozen scores, the threshold is the next floating-point value
above the empirical 0.99 quantile (\texttt{method=higher}) of validation-impostor
scores, with scores at or above it classified as matches; it is then frozen for
one held-out test evaluation. Appendix~\ref{app:attack-details} specifies the
genuine/impostor construction, sampling, exact counts, and achieved false-match
rates. This tests limited verification-rule adaptation, not end-to-end retraining.

\subsection{Recognizer-Only Baseline and Rank Agreement}
\label{subsec:rank-agreement}

OSR alone cannot distinguish subgroup patterns associated with the transformation
from those associated with the verifier. We therefore compute a recognizer-only
baseline using within-demographic impostor pairs. For each group \(G\), we form
pairs of different identities from the same race--gender subgroup and compute
\begin{equation}
\begin{split}
    \mathrm{TNR}_{f}(\tau_{\mathrm{conf}} \mid G)
    =
    \mathbb{E}\big[
    &\mathrm{succ}(I_i,I_j;\tau_{\mathrm{conf}})
    \,\big|\,
    I_i \in G,\,
    I_j \in G, \\
    &\mathrm{id}(I_i)\ne \mathrm{id}(I_j)
    \big].
\end{split}
    \label{eq:tnr}
\end{equation}
If an obfuscated image behaves like a different person from the same demographic
group, its OSR pattern should resemble the within-demographic TNR pattern.

For each method, we compare the subgroup OSR vector
\(\mathbf{o}=\{\mathrm{OSR}_g\}_{g\in\mathcal{G}}\) with the TNR vector
\(\mathbf{t}=\{\mathrm{TNR}_g\}_{g\in\mathcal{G}}\), where \(\mathcal{G}\) is
the set of eight race--gender groups: Asian Female, Asian Male, Black Female,
Black Male, Indian Female, Indian Male, White Female, and White Male. We report
Kendall's \(\tau_b\), Spearman's \(\rho\), and Top1/Top2 overlap. High OSR
means strong verifier resistance at the chosen threshold; high rank agreement
indicates similar subgroup ordering.
This comparison is descriptive and cannot causally attribute disparities to the
recognizer. Pair-construction details appear in
Appendix~\ref{app:implementation_notes}.

\subsection{Fairness Metrics}
\label{subsec:fairness-metrics}

We treat both demographic preservation and verification rejection as success
events. For each success measure, we compute subgroup rates over the eight
intersectional groups: Asian Female, Asian Male, Black Female, Black Male,
Indian Female, Indian Male, White Female, and White Male. We report two fairness
summaries. First, we report the best subgroup, worst subgroup, and best--worst
range. Second, following the FairDeFace-style equality-of-opportunity summary,
we report Average Bias \(\mathrm{AB}@\epsilon_0\) and Demographic Bias
\(\mathrm{DB}@\epsilon_0\) at \(\epsilon_0=0.1\). FairDeFace is a prior
framework for evaluating robustness and fairness of face obfuscation systems
across demographic subgroups~\cite{Khorzooghi2026FairDeFace}; we use its
pairwise and worst-group disparity summaries to make subgroup preservation and
privacy differences comparable.

Average Bias is the fraction of subgroup pairs whose absolute rate gap exceeds
\(\epsilon_0\). Demographic Bias is the fraction of other groups whose rate
exceeds the most disadvantaged group by more than \(\epsilon_0\). These metrics
allow us to measure both the magnitude and the spread of subgroup disparities.

\section{Results}
\label{sec:results}

Subset100 is the development dataset for boundary-family and candidate-index
selection. BFW is used only as an external evaluation dataset; we do not tune
the selected boundary, candidate-index rule, edit budgets, or verifier
thresholds on BFW. Before the final analyses, a cross-dataset embedding screen
and manual review conservatively exclude 25 BFW identities associated with a
confirmed or uncertain Subset100 match. Throughout, AF/AM, BF/BM, IF/IM, and WF/WM denote
Asian, Black, Indian, and White female/male groups, respectively.

\subsection{Development-set selection and freezing}
\label{sec:development-selection}

Table~\ref{tab:compact-development-selection} condenses two robustness screens
over alternative valid instantiations of the constraint. At $\Delta=32$, the
protected-boundary strategies occupy narrow aggregate ranges in race
preservation (83.9--85.5\%) and Face++ OSR (78--83\%). Holding the boundary
fixed, the six candidate-index rules similarly span 84.4--86.6\% race
preservation and 77--81\% OSR. Thus, the sweep tests sensitivity rather than
seeking one uniquely optimal boundary or candidate rule: the alternatives give the same
qualitative privacy--preservation behavior. Within the single-boundary SVM
rows, \texttt{race\_black\_svm} offers high race preservation with competitive
OSR, while C3 lies near both candidate-rule maxima (80\% OSR and 85.6\% race
preservation). We carry C3 forward as a balanced representative to keep the
complete cross-dataset comparison compact, not because it is uniquely optimal
or required for the method to work. Here C3 means the third path-seeded
projected proposal generated separately for each image; it is not one global
direction shared across images. The screening values in this
table come from the original candidate archive and document the choice made
before the final matched rerun. Later tables use regenerated C3 outputs and
explicitly distinguish paired preservation from source-label agreement, so
their percentages should not be substituted into this screen.

\begin{table}[t]
\centering
\caption{Subset100 development-set screening archive. Values are overall
percentages and R is source-folder-label race agreement in the original screen.
The left block compares protected-boundary strategies at $\Delta=32$; the
right block compares deterministic candidate-index rules for
\texttt{race\_black\_svm} at $\Delta=28$. OSR is Face++ obfuscation success.
C3 is retained as a balanced representative rather
than as the maximizer of either individual metric. Final matched-rerun values
are reported in the subsequent tables.}
\label{tab:compact-development-selection}
\small
\setlength{\tabcolsep}{5pt}
\begin{tabular}{lrr@{\hspace{18pt}}lrr}
\toprule
Boundary strategy & R & OSR & Candidate rule & R & OSR \\
\midrule
A, non-SVM all       & 85.0 & 78 & index 1 & 84.4 & \textbf{81} \\
B, SVM all           & 84.9 & 78 & index 2 & 85.4 & 78 \\
C, race black        & \textbf{85.5} & 81 & C3 & 85.6 & 80 \\
C, race black SVM    & 85.1 & 80 & index 4 & \textbf{86.6} & 78 \\
C, race Indian SVM   & 84.9 & 81 & index 5 & 86.1 & 79 \\
C, race White        & 84.4 & 79 & index 6 & 86.0 & 77 \\
C, race White SVM    & 83.9 & \textbf{83} & & & \\
C, race Asian        & 85.2 & 79 & & & \\
C, race Asian SVM    & 84.9 & 79 & & & \\
\bottomrule
\end{tabular}
\end{table}

After development-set selection, we freeze the protected set
$\{\text{gender},\text{race\_black\_svm}\}$, the per-image C3 proposal rule,
and three operating points: $\Delta=28$, $\Delta=32$, and
$\Delta=32$ with vertical push $\beta=4$. The next subsection reports these
same settings on both datasets. Subset100 values remain development-set
descriptions; BFW provides the external generalization evidence.

\subsection{Cross-dataset verification resistance and demographic preservation}
\label{sec:external-validation}

\paragraph{Datasets and common protocol}
Subset100 contains 800 identities (100 in each 
eight intersectional
race--gender groups) and two images per identity, for 1,600 cross-photo
comparisons. It is derived from RFW~\cite{Wang2019RFW} and is used for
development and in-domain description. Independently, we construct an initial
balanced BFW~\cite{Robinson2023BFW} cohort with 82 identities per group and two
images per identity. A cross-dataset screen then conservatively excludes 25
BFW identities associated with confirmed or uncertain matches to Subset100,
leaving 631 identities and 1,262 comparisons. Every reported BFW aggregate is
recomputed on this screened cohort. The same path-derived candidate procedure,
C3 index, edit budgets, pairing rule, and verifier thresholds are used on both
datasets; BFW is not used to choose or retune them. Construction and attrition
details are reported in Appendix~\ref{app:bfw-construction}.

For each identity with images $A$ and $B$, the bidirectional cross-photo
same-identity protocol compares edited $A$ with clean $B$ and edited $B$ with
clean $A$. ArcFace embeddings are
obtained through the DeepFace implementation~\cite{Deng2019ArcFace,Serengil2020DeepFace}
with MTCNN detection, alignment, and the fixed cosine-distance threshold
$0.69$ supplied by that implementation. We report macro OSR over the eight
groups and the fraction of intended comparisons with valid embeddings.
Demographic preservation is paired agreement between the classifier prediction
on an original image and its edited counterpart; race (R), gender (G), and
their conjunction (J) all have 100\% metric coverage for the six C3 rows.

We independently repeat this cross-photo protocol using Amazon Rekognition
\texttt{CompareFaces}.
The API is queried with similarity threshold zero and
\texttt{QualityFilter=NONE} so that available similarity scores are retained;
we then apply $T=80$ offline. This is the documented default operating point
for \texttt{CompareFaces}, not a threshold optimized for our data or a claim of
F1 optimality~\cite{AWSCompareFaces,AWSSimilarityThresholds}. A comparison is
an obfuscation success when its similarity is below $T$. Conditional OSR is
always accompanied by valid-comparison coverage; missing outputs and permanent
API failures are not silently counted as successes. Because ArcFace distance
and Rekognition similarity are not calibrated to a common false-match rate,
their absolute OSRs should not be interpreted as directly exchangeable.

\paragraph{Representative C3 operating points}
Table~\ref{tab:c3-cross-dataset} is the central matched comparison. C3 behavior
transfers closely: at corresponding settings, BFW and Subset100 paired
preservation differs by at most 1.77 percentage points. 
Verifier rejection is somewhat higher on BFW, by 4.89--5.34 ArcFace points and 2.16--2.83 Rekognition points,
so the external result does not arise from choosing an easier operating point
for BFW.

\begin{table*}[t]
\centering
\caption{Matched C3 evaluation on Subset100 and BFW. R/G/J are paired
race/gender/joint preservation. Each verifier cell is macro OSR followed in
parentheses by valid-comparison coverage. All values are percentages.}
\label{tab:c3-cross-dataset}
\small
\setlength{\tabcolsep}{4.5pt}
\begin{tabular}{llrrrrr}
\toprule
Dataset & C3 setting & R & G & J & ArcFace OSR (cov.) & Rekognition OSR (cov.) \\
\midrule
Subset100 & $\Delta=28$           & 89.19 & 90.94 & 81.38 & 66.60 (99.44) & 95.18 (99.81) \\
          & $\Delta=32$           & 87.31 & 90.69 & 79.50 & 68.24 (99.44) & 95.87 (99.88) \\
          & $\Delta=32,\beta=4$  & 81.88 & 90.81 & 74.50 & 70.03 (99.25) & 96.50 (99.88) \\
\midrule
BFW       & $\Delta=28$           & 90.26 & 92.02 & 83.15 & 71.57 (97.70) & 98.01 (99.21) \\
          & $\Delta=32$           & 88.41 & 91.07 & 80.35 & 73.58 (97.46) & 98.34 (99.21) \\
          & $\Delta=32,\beta=4$  & 82.06 & 90.58 & 74.57 & 74.92 (96.83) & 98.66 (99.29) \\
\bottomrule
\end{tabular}
\end{table*}

The operating points form an ordered privacy--preservation trade-off rather
than a single universally best setting. From $\Delta=28$ to
$\Delta=32,\beta=4$, ArcFace OSR increases by 3.43 points on Subset100 and
3.35 points on BFW; Rekognition OSR increases by 1.32 and 0.65 points. Over
the same change, paired race preservation falls by 7.31 and 8.20 points and
joint preservation by 6.88 and 8.58 points, while gender changes by only
$-0.13$ and $-1.44$ points. The vertical-push variant therefore yields a modest increase in verifier rejection, mainly at the expense of race preservation.

\paragraph{Comparison with generative baselines}
For the open-source ArcFace evaluation, earlier matched baseline runs use the
same cross-photo pairing and threshold. On Subset100, DeepPrivacy2 (DP2)
obtains 93.87\% OSR and 57.19/\allowbreak 93.00/\allowbreak 53.25\% R/G/J
preservation; on BFW, these values are 98.61\% and
44.72/\allowbreak 86.88/\allowbreak 40.08\%. CIAGAN obtains 98.65\% OSR with
65.00/\allowbreak 85.47/\allowbreak 55.26\% preservation on Subset100, and
99.00\% with 62.28/\allowbreak 78.60/\allowbreak 48.65\% on BFW. Thus these baselines provide
stronger ArcFace rejection than C3, while C3 retains substantially more race
and joint demographic consistency. DP2 has 99.88\%/98.25\% valid ArcFace
coverage on Subset100/BFW; CIAGAN has 96.75\%/96.04\% because some outputs are
missing or undetectable.

Table~\ref{tab:arcface-subgroup-methods} gives the matched intersectional
ArcFace results. DP2, CIAGAN, and both StyleGAN baselines exceed C3 in macro
OSR on both datasets; StyleGAN0--3/0--4 reach 98.33/96.81\% on BFW and
99.40/99.20\% on Subset100, with 98.97/99.05\% BFW coverage. C3 instead shows
the expected operating-point progression: from $\Delta=28$ to
$\Delta=32,\beta=4$, macro OSR rises from 66.60 to 70.03\% on Subset100 and
from 71.57 to 74.92\% on BFW, while its best--worst gap narrows from 22.32 to
18.08 and from 27.41 to 23.77 points, respectively.

\begin{table*}[t]
\centering
\caption{ArcFace cross-photo same-identity obfuscation success by
intersectional demographic group (\%). Each cell is BFW/Subset100 and is
conditioned on a valid comparison. C3 coverage is reported in
Table~\ref{tab:c3-cross-dataset}; BFW StyleGAN0--3/0--4 coverage is
98.97/99.05\% (Subset100: 100\%).}
\label{tab:arcface-subgroup-methods}
\small
\setlength{\tabcolsep}{3.2pt}
\begin{tabular}{lrrrrrrrrr}
\toprule
Method/setting & AF & AM & BF & BM & IF & IM & WF & WM & Macro \\
\midrule
DeepPrivacy2
 & 97.4/88.9 & 99.4/94.5 & 99.4/98.0 & 98.6/93.5
 & 98.7/90.5 & 97.4/96.0 & 100.0/96.5 & 98.1/93.0
 & 98.6/93.9 \\
CIAGAN
 & 98.7/98.0 & 100.0/100.0 & 98.0/98.9 & 99.3/98.4
 & 98.7/98.0 & 98.7/99.0 & 100.0/98.0 & 98.7/99.0
 & 99.0/98.7 \\
StyleGAN0--3
 & 96.8/99.0 & 96.9/99.0 & 99.4/99.0 & 99.3/99.0
 & 98.7/100.0 & 99.4/100.0 & 98.8/99.5 & 97.5/100.0 & 98.3/99.4 \\
StyleGAN0--4
 & 94.2/97.0 & 96.9/99.5 & 97.4/99.0 & 100.0/99.0
 & 96.7/100.0 & 96.1/100.0 & 96.2/99.0 & 96.9/100.0 & 96.8/99.2 \\
C3, $\Delta=28$
 & 65.6/58.8 & 71.6/59.5 & 67.5/66.8 & 72.7/77.3
 & 56.7/55.0 & 73.5/73.4 & 84.1/73.0 & 80.9/69.0
 & 71.6/66.6 \\
C3, $\Delta=32$
 & 65.4/60.0 & 72.0/61.5 & 68.4/68.7 & 77.5/79.4
 & 58.7/57.5 & 78.8/75.4 & 84.7/74.0 & 83.2/69.5
 & 73.6/68.2 \\
C3, $\Delta=32,\beta=4$
 & 64.1/61.5 & 75.2/63.5 & 68.4/69.8 & 77.3/79.6
 & 66.7/64.0 & 77.0/77.8 & 87.8/72.5 & 82.9/71.5
 & 74.9/70.0 \\
\bottomrule
\end{tabular}
\end{table*}

The privacy comparison becomes more informative when paired with
demographic preservation. Table~\ref{tab:paired-rg-subgroups} gives race and
gender agreement for each intersectional group. DP2 and CIAGAN obtain high
ArcFace OSR but are strongly uneven in race preservation. On BFW, DP2 ranges
from 12.2\% for BF to 96.3\% for WF, and CIAGAN ranges from 12.5\% for IM to
93.7\% for WM. C3 at $\Delta=28$ instead retains paired race at 80.8--97.4\%
on BFW and 83.0--95.5\% on Subset100. Gender is generally more stable, but the
intersectional rows reveal gaps hidden by the macro average; on Subset100 the
C3 BF gender rate is 77.5\% at both $\Delta=28$ and $\Delta=32$.

\begin{table*}[t]
\centering
\caption{Paired demographic preservation by intersectional group (\%).
Each cell is race/gender agreement between the prediction for the original
image and its transformed counterpart. Macro gives equal weight to the eight
groups. This paired definition is available for DP2, CIAGAN, and C3; the
StyleGAN source-label diagnostic is reported separately in
Table~\ref{tab:source-rg-subgroups}.}
\label{tab:paired-rg-subgroups}
\small
\setlength{\tabcolsep}{2.8pt}
\begin{tabular}{llrrrrrrrrr}
\toprule
Dataset & Method/setting & AF & AM & BF & BM & IF & IM & WF & WM & Macro \\
\midrule
BFW & DeepPrivacy2
 & 38.5/89.7 & 22.6/73.2 & 12.2/74.4 & 23.0/95.4
 & 47.3/93.3 & 28.2/90.4 & 96.3/85.4 & 89.6/93.3
 & 44.7/86.9 \\
 & CIAGAN
 & 79.5/87.4 & 86.4/62.3 & 62.7/81.7 & 48.9/73.0
 & 21.3/94.7 & 12.5/71.1 & 93.2/85.2 & 93.7/73.4
 & 62.3/78.6 \\
 & C3, $\Delta=28$
 & 97.4/94.2 & 87.8/88.4 & 84.0/91.0 & 91.4/87.5
 & 88.0/96.0 & 80.8/94.2 & 96.3/93.3 & 96.3/91.5
 & 90.3/92.0 \\
 & C3, $\Delta=32$
 & 95.5/94.9 & 87.2/87.8 & 82.7/91.7 & 88.2/83.6
 & 85.3/95.3 & 76.3/94.2 & 95.7/90.9 & 96.3/90.2
 & 88.4/91.1 \\
 & C3, $\Delta=32,\beta=4$
 & 93.6/92.3 & 83.5/87.8 & 66.0/87.2 & 84.2/84.9
 & 66.0/94.7 & 69.2/94.9 & 97.6/92.1 & 96.3/90.9
 & 82.1/90.6 \\
\midrule
Subset100 & DeepPrivacy2
 & 62.0/91.0 & 41.0/93.5 & 40.0/86.5 & 66.0/98.0
 & 28.5/91.0 & 43.5/96.5 & 82.5/91.0 & 94.0/96.5
 & 57.2/93.0 \\
 & CIAGAN
 & 84.4/85.4 & 85.1/84.6 & 61.6/77.4 & 53.8/89.7
 & 37.4/86.4 & 20.5/86.2 & 86.8/86.8 & 90.4/87.4
 & 65.0/85.5 \\
 & C3, $\Delta=28$
 & 95.5/88.0 & 87.5/96.5 & 86.5/77.5 & 92.5/95.5
 & 83.0/91.0 & 83.0/92.0 & 93.0/91.5 & 92.5/95.5
 & 89.2/90.9 \\
 & C3, $\Delta=32$
 & 93.5/88.0 & 84.0/96.0 & 84.5/77.5 & 92.5/95.0
 & 81.0/91.0 & 79.0/91.5 & 92.0/91.0 & 92.0/95.5
 & 87.3/90.7 \\
 & C3, $\Delta=32,\beta=4$
 & 89.5/87.0 & 78.5/97.5 & 79.5/78.0 & 87.0/93.5
 & 68.5/90.5 & 69.0/95.0 & 91.0/89.5 & 92.0/95.5
 & 81.9/90.8 \\
\bottomrule
\end{tabular}
\end{table*}

\paragraph{Fairness of paired preservation}
Table~\ref{tab:paired-preservation-fairness} reports best--worst range,
AB@$0.1$, and DB@$0.1$ (Section~\ref{subsec:fairness-metrics}). DP2 and CIAGAN
have much larger race disparities than preservation-oriented C3. C3 is not
uniformly fair, however: with stronger editing its race range grows from 12.50
to 23.50 points on Subset100 and from 16.67 to 31.56 on BFW; joint-preservation
gaps also widen. Thus, maximum average privacy is not maximum preservation
fairness.

\begin{table}[t]
\centering
\caption{Fairness of paired race and gender preservation. Each entry is
best--worst range (percentage points) / AB@$0.1$ (\%) / DB@$0.1$ (\%).
Exactly 10 percentage points is within tolerance and is not counted as bias.}
\label{tab:paired-preservation-fairness}

\resizebox{\columnwidth}{!}{%
\begin{tabular}{llrr}
\toprule
Dataset & Method/setting & Race: range/AB/DB & Gender: range/AB/DB \\
\midrule
BFW & DeepPrivacy2 & 84.16/82.1/100.0 & 22.22/46.4/85.7 \\
 & CIAGAN & 81.17/82.1/85.7 & 32.32/60.7/85.7 \\
 & C3, $\Delta=28$ & 16.67/25.0/57.1 & 8.50/0.0/0.0 \\
 & C3, $\Delta=32$ & 20.06/39.3/71.4 & 11.78/10.7/42.9 \\
 & C3, $\Delta=32,\beta=4$ & 31.56/71.4/71.4 & 10.00/3.6/14.3 \\
\midrule
Subset100 & DeepPrivacy2 & 65.50/85.7/100.0 & 11.50/3.6/14.3 \\
 & CIAGAN & 69.89/75.0/100.0 & 12.30/3.6/14.3 \\
 & C3, $\Delta=28$ & 12.50/7.1/14.3 & 19.00/25.0/100.0 \\
 & C3, $\Delta=32$ & 14.50/28.6/57.1 & 18.50/25.0/100.0 \\
 & C3, $\Delta=32,\beta=4$ & 23.50/53.6/71.4 & 19.50/25.0/85.7 \\
\bottomrule
\end{tabular}
}
\end{table}

Table~\ref{tab:rekognition-seven-methods} provides a complementary complete
seven-method, two-dataset matrix. At $T=80$, Rekognition is near ceiling for
the four baselines; C3 remains above 95\% on Subset100 and 98\% on BFW. 
These results show high Rekognition rejection at its default operating point, but the near-ceiling baseline values limit its usefulness for fine-grained method comparison.

\begin{table}[t]
\centering
\caption{Amazon Rekognition cross-photo same-identity evaluation at the fixed
local threshold $T=80$. OSR is
macro-averaged over demographic groups and conditioned on valid comparisons;
coverage is valid comparisons divided by intended comparisons. All values are
percentages.}
\label{tab:rekognition-seven-methods}
\small
\setlength{\tabcolsep}{7pt}
\begin{tabular}{lrrrr}
\toprule
& \multicolumn{2}{c}{Subset100} & \multicolumn{2}{c}{BFW} \\
\cmidrule(lr){2-3}\cmidrule(lr){4-5}
Method/setting & OSR & Coverage & OSR & Coverage \\
\midrule
DeepPrivacy2 & 100.00 & 99.94 & 100.00 & 99.60 \\
CIAGAN & 99.93 & 97.19 & 99.83 & 97.07 \\
StyleGAN0--3 & 100.00 & 100.00 & 100.00 & 100.00 \\
StyleGAN0--4 & 100.00 & 100.00 & 100.00 & 100.00 \\
C3, $\Delta=28$ & 95.18 & 99.81 & 98.01 & 99.21 \\
C3, $\Delta=32$ & 95.87 & 99.88 & 98.34 & 99.21 \\
C3, $\Delta=32,\beta=4$ & 96.50 & 99.88 & 98.66 & 99.29 \\
\bottomrule
\end{tabular}
\end{table}

Appendix Table~\ref{tab:rekognition-subgroup-methods} gives the subgroup matrix. No gap
exceeds the 10-point tolerance at $T=80$: DP2 and StyleGAN are 100\% in every
group, CIAGAN differs only slightly, and C3 ranges are 3.09--3.70 points on BFW
and 5.00--6.50 on Subset100. This ceiling effect makes ArcFace more informative
for subgroup differentiation.

Table~\ref{tab:osr-fairness} summarizes verifier-level fairness. ArcFace ranges
for the two BFW StyleGAN rows are only 2.60 and 5.84 points, whereas C3's
ranges remain larger but decrease with edit strength. At Rekognition's
near-ceiling $T=80$ point every AB and DB value is zero. This threshold-specific
privacy parity does not imply demographic-preservation parity.

\begin{table}[t]
\centering
\caption{Fairness of verifier obfuscation success. Each entry is best--worst
range (\% points) / AB@$0.1$ (\%) / DB@$0.1$ (\%).}
\label{tab:osr-fairness}
\small
\setlength{\tabcolsep}{5pt}
\begin{tabular}{llrr}
\toprule
 &  & ArcFace:  & Rekognition\\
Dataset & Method/setting & range/AB/DB & range/AB/DB \\
\midrule
BFW & DeepPrivacy2 & 2.65/0.0/0.0 & 0.00/0.0/0.0 \\
 & CIAGAN & 1.97/0.0/0.0 & 0.73/0.0/0.0 \\
 & StyleGAN0--3 & 2.60/0.0/0.0 & 0.00/0.0/0.0 \\
 & StyleGAN0--4 & 5.84/0.0/0.0 & 0.00/0.0/0.0 \\
 & C3, $\Delta=28$ & 27.41/46.4/85.7 & 3.70/0.0/0.0 \\
 & C3, $\Delta=32$ & 26.05/50.0/71.4 & 3.70/0.0/0.0 \\
 & C3, $\Delta=32,\beta=4$ & 23.77/50.0/71.4 & 3.09/0.0/0.0 \\
\midrule
Subset100 & DeepPrivacy2 & 9.05/0.0/0.0 & 0.00/0.0/0.0 \\
 & CIAGAN & 2.04/0.0/0.0 & 0.53/0.0/0.0 \\
 & StyleGAN0--3 & 1.00/0.0/0.0 & 0.00/0.0/0.0 \\
 & StyleGAN0--4 & 3.00/0.0/0.0 & 0.00/0.0/0.0 \\
 & C3, $\Delta=28$ & 22.32/46.4/71.4 & 6.50/0.0/0.0 \\
 & C3, $\Delta=32$ & 21.88/42.9/71.4 & 6.49/0.0/0.0 \\
 & C3, $\Delta=32,\beta=4$ & 18.08/25.0/42.9 & 5.00/0.0/0.0 \\
\bottomrule
\end{tabular}
\end{table}

Of 20,034 intended Rekognition comparisons, 19,953 had matching paths and
19,910 were valid; the 81 missing outputs are CIAGAN and 43 further comparisons
produced permanent API errors. Threshold sweeps and failure details appear in
Appendix~\ref{app:rekognition-details}; the C3 ordering is stable while
baselines remain near ceiling.

\subsection{Repeated-Release Linkability}
\label{subsec:linkability-results}

All BFW results use the 631-identity overlap-screened cohort described in Section~\ref{subsec:edited-datasets}. Under cross-photo repeated release---two distinct photographs, each deterministically transformed once---unedited linkability at the fixed ArcFace threshold of 0.69 is 87.6\% on Subset100 and 90.3\% on BFW. C3 reduces it to 29.1--31.7\% and 23.1--26.3\%, respectively, while retaining 95.6--99.0\% pair coverage. DP2 and unconstrained StyleGAN reduce repeated-release linkability further. DP2, however, has substantially lower paired race and joint preservation, while the StyleGAN source-label diagnostic shows strong inheritance from the auxiliary identity. CIAGAN retains substantially more repeated-release linkability. Vertical push is not monotonic across datasets: it lowers BFW linkability but raises it slightly on Subset100.

Threshold-independent metrics show the same pattern. C3 lowers repeated-release
AUC from about 0.96 to 0.69--0.71 on Subset100 and 0.65--0.67 on BFW, while
EER rises from about 9\% to 35--39\%. This reduction is not specific to the
fixed ArcFace threshold, although residual identity signal remains.

Subgroup results also show heterogeneity in coverage and residual linkability.
Across the C3 settings, repeated-release unlinkability varies substantially across demographic groups, while overall pair coverage remains high.
Black-male coverage is the lowest, ranging from 91.0--95.0\% on Subset100 and 86.8--90.8\% on BFW; CIAGAN reaches 80.3\% coverage for Black males on BFW. These subgroup rates are therefore conditional on successful face detection and should not be interpreted as uniform privacy guarantees.

\subsection{Limited Adaptive Verification}
\label{subsec:adaptive-results}

The adaptive evaluation uses the same overlap-screened BFW cohort, with all held-out test identities covered by the cross-dataset screen. At the validation-selected 1\% false-match-rate operating point, C3 retains high
rejection under the limited adaptive verifier: 93.2--94.9\% for source--obfuscated and 96.6--98.3\% for obfuscated--obfuscated comparisons.
Adaptation produces only small changes relative to frozen cosine.
Appendix~\ref{app:attack-details} gives held-out false-match rates for both.
AUC remains about 0.72 for source--obfuscated and 0.62--0.64 for
obfuscated--obfuscated pairs, indicating residual identity information.
These results support robustness to limited adaptation, not anonymity.
Adaptive-verifier subgroup results should be interpreted cautiously because each subgroup contains only about 14--30 valid positive test pairs. We therefore treat subgroup differences in this experiment as descriptive rather than as evidence of statistically established privacy disparities. 
Full linkability AUC/EER, coverage, adaptive model-selection, and subgroup details appear in Appendix~\ref{app:attack-details}.

\begin{table}[t]
\centering
\caption{Repeated-release linkability and limited-adaptive verification.
\textbf{Panel A} reports fixed-threshold obfuscated--obfuscated (O--O)
linkability and valid-pair coverage using the ArcFace distance threshold
$\tau=0.69$; lower linkability is better.
\textbf{Panel B} reports held-out test AUC (unitless) / OSR (\%) for the
limited-adaptive experiment on the overlap-screened BFW cohort, using a
validation-selected operating point targeting a 1\% false-match rate.
Lower AUC and higher OSR indicate stronger resistance to the evaluated
verifier. Frozen and adaptive results in Panel B use the same
validation-selected operating-point criterion.}
\label{tab:attack-summary}
\small

\textbf{Panel A: Repeated-release linkability at fixed ArcFace threshold}
\vspace{2pt}

\setlength{\tabcolsep}{5pt}
\begin{tabular}{lrr}
\toprule
Method & Subset100 O--O Link/Cov. & BFW O--O Link/Cov. \\
\midrule
Original                  & 87.6/100.0 & 90.3/98.3 \\
DeepPrivacy2              & 27.8/99.8  & 19.7/98.1 \\
CIAGAN                    & 68.0/94.0  & 74.3/94.3 \\
C3, $\Delta=28$           & 31.1/99.0  & 26.3/97.5 \\
C3, $\Delta=32$           & 29.1/98.9  & 25.4/96.8 \\
C3, $\Delta=32,\beta=4$   & 31.7/98.5  & 23.1/95.6 \\
StyleGAN0--3              & 3.3/99.8   & 3.8/99.8 \\
StyleGAN0--4              & 6.1/99.8   & 8.1/100.0 \\
\bottomrule
\end{tabular}

\vspace{6pt}

\textbf{Panel B: Limited adaptive verification on BFW}
\vspace{2pt}

\setlength{\tabcolsep}{5pt}
\begin{tabular}{lrrrr}
\toprule
& \multicolumn{2}{c}{Source--obfuscated}
& \multicolumn{2}{c}{Obfuscated--obfuscated} \\
\cmidrule(lr){2-3}\cmidrule(lr){4-5}
Method & Frozen & Adaptive & Frozen & Adaptive \\
\midrule
DeepPrivacy2              & 0.556/99.6 & 0.534/99.2 & 0.563/99.2 & 0.557/100.0 \\
CIAGAN                    & 0.597/97.0 & 0.581/97.0 & 0.796/85.3 & 0.815/83.6 \\
C3, $\Delta=28$           & 0.723/94.1 & 0.726/94.9 & 0.643/96.6 & 0.643/96.6 \\
C3, $\Delta=32$           & 0.717/92.4 & 0.716/93.2 & 0.640/97.4 & 0.633/97.4 \\
C3, $\Delta=32,\beta=4$   & 0.717/94.1 & 0.723/94.5 & 0.626/98.3 & 0.617/98.3 \\
StyleGAN0--3              & 0.532/99.2 & 0.496/97.9 & 0.541/99.2 & 0.485/99.2 \\
StyleGAN0--4              & 0.545/99.2 & 0.529/97.9 & 0.603/98.3 & 0.545/98.3 \\
\bottomrule
\end{tabular}
\end{table}

\subsection{Recognizer-aware subgroup interpretation}
\label{sec:results-osr-tnr-rank}

OSR alone cannot causally attribute subgroup disparities to either the
obfuscation method or the verifier. We therefore compare subgroup OSR
descriptively with recognizer-only baselines derived from TPR and TNR.
Same-identity unmodified pairs define OSR from TPR, while within-demographic
impostor pairs define the main TNR reference. A successful
demographic-preserving edit should move genuine pairs away from the low-OSR
TPR regime and toward the high-TNR same-demographic impostor regime.

Table~\ref{tab:tpr-tnr-baselines} shows that unmodified genuine pairs have
only about 12\% OSR, while within-demographic impostor rejection is 93--94\%
overall. 
ArcFace cross-demographic TNR is nearly saturated at 99.5\%, making
it less informative for interpreting intersectional ranks. 
The edited rows therefore show a substantial increase in verifier rejection relative to the genuine-pair baseline, 
but their subgroup ordering should be compared primarily with
within-demographic TNR.

\begin{table*}[t]
\centering
\caption{Subset100 recognizer-only baselines used to interpret subgroup OSR.
Same-identity OSR is $1-\mathrm{TPR}$ on genuine pairs; within-demographic TNR
is measured on impostor pairs from the same subgroup. Face++ values retain the
integer precision of the archived development summary; ArcFace values are
shown at the available precision.}
\label{tab:tpr-tnr-baselines}
\small
\begin{tabular}{@{}lccccccccc@{}}
\toprule
Metric & Overall & AF & AM & BF & BM & IF & IM & WF & WM \\
\midrule
Face++ OSR from TPR      & 12    & 7     & 11    & 17    & 17    & 10    & 14    & 13     & 10     \\
Face++ within-demo TNR   & 93    & 89    & 90    & 92    & 92    & 84    & 96    & 99     & 98     \\
ArcFace OSR from TPR     & 12.38 & 7.00  & 11.00 & 17.00 & 17.00 & 10.00 & 14.00 & 13.00  & 10.00  \\
ArcFace within-demo TNR  & 94.44 & 90.00 & 95.50 & 93.00 & 94.00 & 88.00 & 96.50 & 99.00  & 99.50  \\
ArcFace cross-demo TNR   & 99.50 & 99.50 & 99.50 & 98.50 & 100.00 & 99.00 & 99.50 & 100.00 & 100.00 \\
\bottomrule
\end{tabular}
\end{table*}

Appendix Table~\ref{tab:osr-tnr-rank-summary} summarizes row-wise rank
agreement on the Subset100 development sweep. Face++ is mostly low or negative, showing
that the edit can reshape which subgroups receive more privacy rather than
merely reproducing the verifier's baseline ordering. ArcFace is mixed: some
plain or mild-push rows partly follow its within-demographic TNR ordering,
while stronger variants can weaken or reverse that relationship. StyleGAN
shows only weak positive agreement, and its near-saturated OSR makes small
rank differences fragile. These comparisons show how method-specific subgroup
ordering relates to the recognizer baseline, but cannot identify the cause of a
subgroup gap.

\subsection{Additional development-set sensitivity}
\label{sec:development-sensitivity}

The broader Subset100 sweep shows that larger movement budgets or vertical
push generally raise OSR while mainly reducing race and joint preservation;
mean gender agreement changes less. Full Face++ and ArcFace sweeps, rank
correlations, StyleMix seed-inheritance diagnostics, and threshold analyses
appear in Appendix~\ref{app:supplementary-results}.

\subsection{Secondary source-label diagnostic}
\label{sec:source-label-preservation}

Paired original--output prediction agreement is our primary preservation
measure. For continuity with the prior submission,
Appendix Tables~\ref{tab:compact-source-label-preservation}
and~\ref{tab:source-rg-subgroups} report source-folder-label agreement, which
is neither classifier accuracy against ground truth nor interchangeable with
the paired rates in Table~\ref{tab:paired-rg-subgroups}. The diagnostic
nevertheless supports the same qualitative interpretation: C3 more often
retains source race and gender, whereas unconstrained StyleMix frequently
follows the auxiliary seed.

\section{Overall Takeaways and Discussion}
\label{sec:discussion}

Maximizing verifier rejection can alter attributes needed for subgroup audits.
Where applications need these attributes, report preservation and coverage
alongside rejection. Where they are sensitive, favor suppression or redaction.

\paragraph{Transfer to BFW}
Alternative boundaries and candidate rules show similar aggregate behavior.
We apply representative C3 settings to BFW without retuning. Paired race,
gender, and joint preservation differ by at most 1.77 points across datasets
at matched settings (Section~\ref{sec:limitations}).

\paragraph{Privacy strength mainly trades against race preservation}
From $\Delta=28$ to $\Delta=32,\beta=4$, ArcFace OSR rises by 3.43 points on
Subset100 and 3.35 on BFW, while race preservation falls by 7.31 and 8.20
points. Joint preservation falls similarly, but gender changes by only
$-0.13$ and $-1.44$ points. Thus, $\Delta=28$ favors preservation, $\Delta=32$
is intermediate, and vertical push favors rejection. Strict projection preserves
the specified linear scores up to numerical precision, not image-domain
attributes. Generator and classifier nonlinearities still allow prediction
drift. The vertical-push pre-step is not subject to the projection guarantee.

\paragraph{Baselines expose a different trade-off}
DP2, CIAGAN, and StyleGAN achieve higher ArcFace OSR than C3; StyleGAN reaches
98.33/96.81\% on BFW and near-ceiling Rekognition OSR on both datasets.
C3 has greater paired race and joint agreement than DP2 and CIAGAN.
StyleGAN lacks paired predictions: its separate Subset100 source-label
diagnostic shows about 26\% race agreement and frequent agreement with the
auxiliary seed.

\paragraph{Qualitative verifier agreement}
Both verifiers show rising C3 rejection with edit strength and higher
rejection on BFW at matched settings. Rekognition's $T=80$ nearly saturates
the generative baselines, limiting their ranking. Comparing at a common
false-match rate remains future work.

\paragraph{Residual linkability and limited adaptation qualify the privacy claim}
At the fixed ArcFace threshold, separately transformed photos remain linked
for 29.1--31.7\% of Subset100 and 23.1--26.3\% of screened BFW identities,
down from 87.6\% and 90.3\%. This is a cross-photo comparison, not a test of
repeated randomized edits of the same photograph. On held-out identities,
adaptation with a linear
head on frozen ArcFace embeddings leaves C3 OSR high: 93.2--94.9\% for
source--obfuscated and 96.6--98.3\% for obfuscated--obfuscated pairs at the
validation-selected threshold targeting 1\% FMR. Rejection changes little
relative to frozen cosine, yet above-chance AUC shows residual identity
signal. Neither test establishes anonymity or robustness to stronger attacks.

\paragraph{Coverage and subgroup heterogeneity remain part of the result}
Missing outputs can inflate conditional OSR. CIAGAN covers about 97\% of
both datasets. Of 43 permanent Rekognition API errors, 34 occur on BFW and
20 of those occur in the Black-male subgroup. Read conditional rejection
rates alongside subgroup coverage (Appendix~\ref{app:rekognition-details}).

\paragraph{Privacy fairness is not preservation fairness}
With stronger C3 editing, the ArcFace OSR range narrows from 22.32 to 18.08
points on Subset100 and from 27.41 to 23.77 on BFW, while the paired
race-preservation range widens from 12.50 to 23.50 and from 16.67 to 31.56
points; joint gaps widen too. Rekognition's near-ceiling results stay within
the 10-point tolerance but do not establish parity at a more discriminating
threshold. The weaker C3 setting is preferable when demographic consistency
is primary, whereas vertical push prioritizes average verifier rejection.

\paragraph{Recognizer baselines qualify subgroup OSR}
Unmodified genuine pairs yield about 12\% OSR, versus 93--94\% impostor TNR
within demographics. C3 moves genuine-pair rejection toward that baseline.
Rank agreement is mostly weak or negative for Face++ and mixed for ArcFace.
This comparison cannot attribute disparities to the verifier, the edit, or
their interaction.

Intersectional disparities remain. Future work includes better boundaries,
subgroup-aware selection, verifier calibration, and independent overlap checks.

\section{Limitations}
\label{sec:limitations}

\paragraph{Latent-score versus image-domain preservation}
For strictly projected variants, nullspace projection preserves the specified
linear latent scores up to numerical precision; the vertical-push pre-step is
not subject to this constraint. Boundary errors, generator nonlinearity, and
underrepresented seed groups can still produce image-domain drift, especially
for race and stronger edits.

\paragraph{Classifier and label dependence}
Prediction agreement can reflect classifier bias or uncertainty despite
filtering. Inversion screening was manual, but classifier families used in
label construction or filtering and boundary learning also contribute to
evaluation. No independent classifiers or human raters assessed the final
outputs. The four race and two gender labels are audit categories, not
definitive descriptions of identity or presentation.

\paragraph{Inversion effects}
Unsatisfactory Subset100 reconstructions received 1,000 extra optimization
steps. If still inadequate, we substituted a visually accepted inversion of a
different photo of the same identity. We did not log intervention counts, and
no unedited-reconstruction verification baseline is available to separate
inversion from editing effects.

\paragraph{Generator and dataset scope}
The implementation uses the FFHQ-trained StyleGAN2 and is evaluated on Subset100 and BFW.
Other generators, inversion methods, datasets, capture conditions, protected
directions, or demographic taxonomies may yield different trade-offs.

\paragraph{Limited threat models}
The study covers fixed ArcFace, Face++, and Rekognition verifiers, repeated-release
linkability, and a limited adaptive linear head over frozen ArcFace embeddings.
It does not cover end-to-end adaptive retraining, human recognition, or open-set
identification, nor identity cues outside the face; high OSR is therefore not
an anonymity guarantee.

\paragraph{No controlled projection ablation}
We did not evaluate an otherwise identical unprojected editor while holding the
source latents, proposal directions, frozen layers, and movement budgets fixed.
StyleMix changes both latent construction and editing and therefore contextualizes
the trade-off but does not isolate the projection's causal contribution.


\section{Conclusion}
\label{sec:conclusion}

We introduced a constrained latent editor that reduces verifier linkage while
limiting selected protected-attribute directions, treating demographic
preservation as application-dependent and measuring image-domain outputs
empirically. Across datasets, it offers a favorable privacy--preservation
trade-off, although stronger edits can widen race and joint disparities.
Residual cross-photo linkability and limited adaptation show that high rejection
guarantees neither demographic stability, equitable protection, nor anonymity.
Face obfuscation is therefore multi-objective: privacy, application-relevant
semantic preservation, subgroup fairness, and coverage should be reported
jointly.

\section{Ethical Considerations}
\label{sec:ethics}

This work studies face obfuscation, a technology intended to reduce unwanted biometric identification and long-term identity linkability. Such systems can protect the privacy of users who share facial images online or appear in public visual data. However, face obfuscation can also be misused, for example, to evade accountability, manipulate identity cues, or generate misleading demographic representations. We therefore frame the method as a privacy-preserving transformation tool and evaluate it jointly across identity protection, demographic preservation, and subgroup fairness rather than optimizing verifier rejection alone. 
Demographic-preserving obfuscation should therefore be used only when retaining the selected attributes serves an explicit application need and is consistent with appropriate consent or governance. Preserving visible demographic cues can reduce the anonymity set or facilitate profiling; when those attributes should themselves be concealed, demographic suppression or redaction is the more appropriate objective.

Our experiments use existing face datasets and pretrained models for research evaluation. We do not collect new images from human participants, conduct user studies, or attempt to identify individuals. The evaluation is performed at the aggregate subgroup level, and the goal is to understand whether obfuscation methods preserve protected demographic attributes and provide comparable privacy protection across groups. Because demographic labels and classifier predictions are imperfect and socially sensitive, we treat race and gender categories as operational labels used for auditing rather than as complete or definitive descriptions of identity.

The proposed method is not intended to infer, validate, or assign demographic identity to individuals in deployment. Instead, demographic classifiers and latent boundaries are used to measure and constrain whether an obfuscation pipeline changes the attributes used in the evaluation protocol. We report subgroup disparities to avoid hiding weaker protection for particular groups behind average privacy scores. This is especially important for face obfuscation, where uneven protection can translate into uneven exposure to re-identification risk.

\section{Open Science}
\label{sec:open-science}

To support reproducibility, we will release the code used to construct and
audit the evaluation datasets, generate the proposed constrained latent
edits, run the StyleMix baselines, and reproduce the preservation, privacy,
and fairness results reported in this work. The release will include the
DeepPrivacy2 and CIAGAN inference wrappers and configuration records; the
ArcFace, Face++, and Amazon Rekognition evaluation scripts; the cross-dataset
identity-overlap audit and exclusion records; and code for repeated-release
linkability, the identity-disjoint train/validation/test split used for limited
adaptive verification, demographic-preservation rates, OSR/TNR, subgroup
disparities, and the final tables. We will also provide environment and configuration files,
checkpoint identifiers, deterministic seed rules, and documentation
describing the expected directory structure and the steps needed to
reproduce the experiments from locally prepared latent representations.

Because the experiments use face images, we will not redistribute raw
datasets or derived images unless their licenses explicitly permit it.
Instead, we will provide preprocessing and filtering scripts,
evaluation-subset manifests, attrition summaries, and pseudonymous
source--output matching records sufficient to reconstruct each evaluated
comparison from the original datasets. We will also document how to obtain
the required public datasets, pretrained models, and checkpoints. Any
artifacts whose redistribution is restricted will be represented through
paths, pseudonymous identifiers, or checksums rather than image content.

For third-party services, we will release the Face++ and Amazon Rekognition
query, retry, rate-limiting, caching, failure-logging, and aggregation code,
but not API credentials. Where permitted by the applicable service terms, we
will additionally provide cached non-image response fields or aggregate
outputs after removing file paths and identity identifiers. These artifacts
will allow the reported tables to be regenerated without redistributing face
images or repeating billable API requests.

\section{AI Use Statement}
\label{sec:ai-use}

The authors used AI-assisted writing tools during manuscript preparation for language polishing, grammar correction, and improving clarity of explanations. These tools were not used to generate experimental results, create or modify datasets, run evaluations, select reported findings, or make scientific conclusions. All technical content, mathematical formulation, experiments, analysis, and final text were reviewed, verified, and approved by the authors, who take full responsibility for the manuscript.

\begin{acks}
This material is based upon work supported by the National Science Foundation
(NSF) under Award Nos.~2107296 and 2239646. Any opinions, findings,
conclusions, or recommendations expressed in this material are those of the
authors and do not necessarily reflect the views of the NSF.

We thank Atoosa Karami for assisting with the manual review and labeling of
the BFW and Subset100 evaluation subsets.
\end{acks}

\bibliographystyle{ACM-Reference-Format}
\bibliography{main}


\begin{thebibliography}{41}


\ifx \showCODEN    \undefined \def \showCODEN     #1{\unskip}     \fi
\ifx \showDOI      \undefined \def \showDOI       #1{#1}\fi
\ifx \showISBNx    \undefined \def \showISBNx     #1{\unskip}     \fi
\ifx \showISBNxiii \undefined \def \showISBNxiii  #1{\unskip}     \fi
\ifx \showISSN     \undefined \def \showISSN      #1{\unskip}     \fi
\ifx \showLCCN     \undefined \def \showLCCN      #1{\unskip}     \fi
\ifx \shownote     \undefined \def \shownote      #1{#1}          \fi
\ifx \showarticletitle \undefined \def \showarticletitle #1{#1}   \fi
\ifx \showURL      \undefined \def \showURL       {\relax}        \fi
\providecommand\bibfield[2]{#2}
\providecommand\bibinfo[2]{#2}
\providecommand\natexlab[1]{#1}
\providecommand\showeprint[2][]{arXiv:#2}

\bibitem[Abdal et~al\mbox{.}(2019)]%
        {Abdal2019Image2StyleGAN}
\bibfield{author}{\bibinfo{person}{Rameen Abdal}, \bibinfo{person}{Yipeng Qin}, {and} \bibinfo{person}{Peter Wonka}.} \bibinfo{year}{2019}\natexlab{}.
\newblock \showarticletitle{Image2StyleGAN: How to Embed Images into the StyleGAN Latent Space?}. In \bibinfo{booktitle}{\emph{Proceedings of the IEEE/CVF International Conference on Computer Vision (ICCV)}}.
\newblock


\bibitem[{Amazon Web Services}(2026a)]%
        {AWSCompareFaces}
\bibfield{author}{\bibinfo{person}{{Amazon Web Services}}.} \bibinfo{year}{2026}\natexlab{a}.
\newblock \bibinfo{title}{{CompareFaces}---Amazon Rekognition API Reference}.
\newblock \bibinfo{howpublished}{\url{https://docs.aws.amazon.com/rekognition/latest/APIReference/API_CompareFaces.html}}.
\newblock
\newblock
\shownote{Accessed 2026-10-20}.


\bibitem[{Amazon Web Services}(2026b)]%
        {AWSSimilarityThresholds}
\bibfield{author}{\bibinfo{person}{{Amazon Web Services}}.} \bibinfo{year}{2026}\natexlab{b}.
\newblock \bibinfo{title}{Using Similarity Thresholds for Associating and Matching Faces}.
\newblock \bibinfo{howpublished}{\url{https://docs.aws.amazon.com/rekognition/latest/dg/thresholds-collections.html}}.
\newblock
\newblock
\shownote{Accessed 2026-10-20}.


\bibitem[Buolamwini and Gebru(2018)]%
        {Buolamwini2018GenderShades}
\bibfield{author}{\bibinfo{person}{Joy Buolamwini} {and} \bibinfo{person}{Timnit Gebru}.} \bibinfo{year}{2018}\natexlab{}.
\newblock \showarticletitle{Gender Shades: Intersectional Accuracy Disparities in Commercial Gender Classification}. In \bibinfo{booktitle}{\emph{Proceedings of the Conference on Fairness, Accountability and Transparency}}.
\newblock


\bibitem[Chandrasekaran et~al\mbox{.}(2021)]%
        {Chandrasekaran2021FaceOff}
\bibfield{author}{\bibinfo{person}{Varun Chandrasekaran}, \bibinfo{person}{Chuhan Gao}, \bibinfo{person}{Brian Tang}, \bibinfo{person}{Kassem Fawaz}, \bibinfo{person}{Somesh Jha}, {and} \bibinfo{person}{Suman Banerjee}.} \bibinfo{year}{2021}\natexlab{}.
\newblock \showarticletitle{Face-Off: Adversarial Face Obfuscation}.
\newblock \bibinfo{journal}{\emph{Proceedings on Privacy Enhancing Technologies}} \bibinfo{volume}{2021}, \bibinfo{number}{2} (\bibinfo{year}{2021}).
\newblock


\bibitem[Cherepanova et~al\mbox{.}(2021)]%
        {Cherepanova2021LowKey}
\bibfield{author}{\bibinfo{person}{Valeriia Cherepanova}, \bibinfo{person}{Micah Goldblum}, \bibinfo{person}{Harrison Foley}, \bibinfo{person}{Shiyuan Duan}, \bibinfo{person}{John~P. Dickerson}, \bibinfo{person}{Gavin Taylor}, {and} \bibinfo{person}{Tom Goldstein}.} \bibinfo{year}{2021}\natexlab{}.
\newblock \showarticletitle{LowKey: Leveraging Adversarial Attacks to Protect Social Media Users from Facial Recognition}. In \bibinfo{booktitle}{\emph{International Conference on Learning Representations (ICLR)}}.
\newblock


\bibitem[Deng et~al\mbox{.}(2019)]%
        {Deng2019ArcFace}
\bibfield{author}{\bibinfo{person}{Jiankang Deng}, \bibinfo{person}{Jia Guo}, \bibinfo{person}{Niannan Xue}, {and} \bibinfo{person}{Stefanos Zafeiriou}.} \bibinfo{year}{2019}\natexlab{}.
\newblock \showarticletitle{ArcFace: Additive Angular Margin Loss for Deep Face Recognition}. In \bibinfo{booktitle}{\emph{Proceedings of the IEEE/CVF Conference on Computer Vision and Pattern Recognition (CVPR)}}.
\newblock


\bibitem[Dufaux and Ebrahimi(2006)]%
        {Dufaux2006}
\bibfield{author}{\bibinfo{person}{Fr{\'e}d{\'e}ric Dufaux} {and} \bibinfo{person}{Touradj Ebrahimi}.} \bibinfo{year}{2006}\natexlab{}.
\newblock \showarticletitle{Scrambling for Video Surveillance with Privacy}. In \bibinfo{booktitle}{\emph{Proceedings of the IEEE Computer Society Conference on Computer Vision and Pattern Recognition Workshops}}. \bibinfo{pages}{160--160}.
\newblock
\urldef\tempurl%
\url{https://doi.org/10.1109/CVPRW.2006.184}
\showDOI{\tempurl}


\bibitem[Evtimov et~al\mbox{.}(2021)]%
        {Evtimov2021FoggySight}
\bibfield{author}{\bibinfo{person}{Ivan Evtimov}, \bibinfo{person}{Pascal Sturmfels}, {and} \bibinfo{person}{Tadayoshi Kohno}.} \bibinfo{year}{2021}\natexlab{}.
\newblock \showarticletitle{FoggySight: A Scheme for Facial Lookup Privacy}.
\newblock \bibinfo{journal}{\emph{Proceedings on Privacy Enhancing Technologies}} \bibinfo{volume}{2021}, \bibinfo{number}{3} (\bibinfo{year}{2021}), \bibinfo{pages}{204--226}.
\newblock


\bibitem[Fan(2019)]%
        {Fan2019}
\bibfield{author}{\bibinfo{person}{Liyue Fan}.} \bibinfo{year}{2019}\natexlab{}.
\newblock \showarticletitle{Practical Image Obfuscation with Provable Privacy}. In \bibinfo{booktitle}{\emph{Proceedings of the IEEE International Conference on Multimedia and Expo (ICME)}}. \bibinfo{pages}{784--789}.
\newblock
\urldef\tempurl%
\url{https://doi.org/10.1109/ICME.2019.00140}
\showDOI{\tempurl}


\bibitem[Gross et~al\mbox{.}(2006)]%
        {Gross2006ModelBasedDeidentification}
\bibfield{author}{\bibinfo{person}{Ralph Gross}, \bibinfo{person}{Latanya Sweeney}, \bibinfo{person}{Fernando de~la Torre}, {and} \bibinfo{person}{Simon Baker}.} \bibinfo{year}{2006}\natexlab{}.
\newblock \showarticletitle{Model-Based Face De-Identification}. In \bibinfo{booktitle}{\emph{Proceedings of the IEEE Computer Society Conference on Computer Vision and Pattern Recognition Workshops}}. \bibinfo{pages}{161--161}.
\newblock
\urldef\tempurl%
\url{https://doi.org/10.1109/CVPRW.2006.125}
\showDOI{\tempurl}


\bibitem[Grother et~al\mbox{.}(2019)]%
        {Grother2019FRVT}
\bibfield{author}{\bibinfo{person}{Patrick~J. Grother}, \bibinfo{person}{Mei~L. Ngan}, {and} \bibinfo{person}{Kayee~K. Hanaoka}.} \bibinfo{year}{2019}\natexlab{}.
\newblock \bibinfo{booktitle}{\emph{Face Recognition Vendor Test ({FRVT}) Part 3: Demographic Effects}}.
\newblock \bibinfo{type}{{T}echnical {R}eport} NISTIR 8280. \bibinfo{institution}{National Institute of Standards and Technology}.
\newblock
\urldef\tempurl%
\url{https://doi.org/10.6028/NIST.IR.8280}
\showDOI{\tempurl}


\bibitem[Hardt et~al\mbox{.}(2016)]%
        {Hardt2016EO}
\bibfield{author}{\bibinfo{person}{Moritz Hardt}, \bibinfo{person}{Eric Price}, {and} \bibinfo{person}{Nati Srebro}.} \bibinfo{year}{2016}\natexlab{}.
\newblock \showarticletitle{Equality of Opportunity in Supervised Learning}. In \bibinfo{booktitle}{\emph{Advances in Neural Information Processing Systems}}.
\newblock


\bibitem[H{\"a}rk{\"o}nen et~al\mbox{.}(2020)]%
        {Harkonen2020GANSpace}
\bibfield{author}{\bibinfo{person}{Erik H{\"a}rk{\"o}nen}, \bibinfo{person}{Aaron Hertzmann}, \bibinfo{person}{Jaakko Lehtinen}, {and} \bibinfo{person}{Sylvain Paris}.} \bibinfo{year}{2020}\natexlab{}.
\newblock \showarticletitle{{GANSpace}: Discovering Interpretable {GAN} Controls}. In \bibinfo{booktitle}{\emph{Advances in Neural Information Processing Systems}}.
\newblock


\bibitem[Hukkel{\aa}s and Lindseth(2023)]%
        {Hukkelas2023DeepPrivacy2}
\bibfield{author}{\bibinfo{person}{H{\aa}kon Hukkel{\aa}s} {and} \bibinfo{person}{Frank Lindseth}.} \bibinfo{year}{2023}\natexlab{}.
\newblock \showarticletitle{DeepPrivacy2: Towards Realistic Full-Body Anonymization}. In \bibinfo{booktitle}{\emph{Proceedings of the IEEE/CVF Winter Conference on Applications of Computer Vision (WACV)}}. \bibinfo{pages}{1329--1338}.
\newblock


\bibitem[Hukkel{\aa}s et~al\mbox{.}(2019)]%
        {Hukkelas2019DeepPrivacy}
\bibfield{author}{\bibinfo{person}{H{\aa}kon Hukkel{\aa}s}, \bibinfo{person}{Rudolf Mester}, {and} \bibinfo{person}{Frank Lindseth}.} \bibinfo{year}{2019}\natexlab{}.
\newblock \showarticletitle{DeepPrivacy: A Generative Adversarial Network for Face Anonymization}. In \bibinfo{booktitle}{\emph{Proceedings of the International Symposium on Visual Computing}}. \bibinfo{pages}{565--578}.
\newblock


\bibitem[Jocher et~al\mbox{.}(2023)]%
        {Jocher2023YOLO}
\bibfield{author}{\bibinfo{person}{Glenn Jocher}, \bibinfo{person}{Ayush Chaurasia}, {and} \bibinfo{person}{Jing Qiu}.} \bibinfo{year}{2023}\natexlab{}.
\newblock \bibinfo{booktitle}{\emph{Ultralytics YOLO}}.
\newblock
\urldef\tempurl%
\url{https://github.com/ultralytics/ultralytics}
\showURL{%
\tempurl}


\bibitem[K{\"a}rkk{\"a}inen and Joo(2021)]%
        {Karkkainen2021FairFace}
\bibfield{author}{\bibinfo{person}{Kimmo K{\"a}rkk{\"a}inen} {and} \bibinfo{person}{Jungseock Joo}.} \bibinfo{year}{2021}\natexlab{}.
\newblock \showarticletitle{FairFace: Face Attribute Dataset for Balanced Race, Gender, and Age for Bias Measurement and Mitigation}. In \bibinfo{booktitle}{\emph{Proceedings of the IEEE/CVF Winter Conference on Applications of Computer Vision (WACV)}}. \bibinfo{pages}{1548--1558}.
\newblock


\bibitem[Karras et~al\mbox{.}(2021)]%
        {Karras2021StyleGAN3}
\bibfield{author}{\bibinfo{person}{Tero Karras}, \bibinfo{person}{Miika Aittala}, \bibinfo{person}{Samuli Laine}, \bibinfo{person}{Erik H{\"a}rk{\"o}nen}, \bibinfo{person}{Janne Hellsten}, \bibinfo{person}{Jaakko Lehtinen}, {and} \bibinfo{person}{Timo Aila}.} \bibinfo{year}{2021}\natexlab{}.
\newblock \showarticletitle{Alias-Free Generative Adversarial Networks}. In \bibinfo{booktitle}{\emph{Advances in Neural Information Processing Systems}}.
\newblock


\bibitem[Karras et~al\mbox{.}(2019)]%
        {Karras2019StyleGAN}
\bibfield{author}{\bibinfo{person}{Tero Karras}, \bibinfo{person}{Samuli Laine}, {and} \bibinfo{person}{Timo Aila}.} \bibinfo{year}{2019}\natexlab{}.
\newblock \showarticletitle{A Style-Based Generator Architecture for Generative Adversarial Networks}. In \bibinfo{booktitle}{\emph{Proceedings of the IEEE/CVF Conference on Computer Vision and Pattern Recognition (CVPR)}}. \bibinfo{pages}{4401--4410}.
\newblock


\bibitem[Karras et~al\mbox{.}(2020)]%
        {Karras2020StyleGAN2}
\bibfield{author}{\bibinfo{person}{Tero Karras}, \bibinfo{person}{Samuli Laine}, \bibinfo{person}{Miika Aittala}, \bibinfo{person}{Janne Hellsten}, \bibinfo{person}{Jaakko Lehtinen}, {and} \bibinfo{person}{Timo Aila}.} \bibinfo{year}{2020}\natexlab{}.
\newblock \showarticletitle{Analyzing and Improving the Image Quality of {StyleGAN}}. In \bibinfo{booktitle}{\emph{Proceedings of the IEEE/CVF Conference on Computer Vision and Pattern Recognition (CVPR)}}. \bibinfo{pages}{8110--8119}.
\newblock


\bibitem[Labarbarie et~al\mbox{.}(2025)]%
        {Labarbarie2025ReversibleAnon}
\bibfield{author}{\bibinfo{person}{Pol Labarbarie}, \bibinfo{person}{Vincent Itier}, {and} \bibinfo{person}{William Puech}.} \bibinfo{year}{2025}\natexlab{}.
\newblock \showarticletitle{Secure and Reversible Face Anonymization with Diffusion Models}.
\newblock \bibinfo{journal}{\emph{arXiv preprint arXiv:2510.01031}} (\bibinfo{year}{2025}).
\newblock


\bibitem[Leibl and Mayer(2024)]%
        {Leibl2024StablePrivacy}
\bibfield{author}{\bibinfo{person}{Andreas Leibl} {and} \bibinfo{person}{Helmut Mayer}.} \bibinfo{year}{2024}\natexlab{}.
\newblock \showarticletitle{StablePrivacy: Diffusion-Based Privacy Enhancement for Face Image Datasets}. In \bibinfo{booktitle}{\emph{British Machine Vision Conference Workshops}}.
\newblock


\bibitem[Li et~al\mbox{.}(2023)]%
        {li2023privacy}
\bibfield{author}{\bibinfo{person}{Jingzhi Li}, \bibinfo{person}{Hua Zhang}, \bibinfo{person}{Siyuan Liang}, \bibinfo{person}{Pengwen Dai}, {and} \bibinfo{person}{Xiaochun Cao}.} \bibinfo{year}{2023}\natexlab{}.
\newblock \showarticletitle{Privacy-Enhancing Face Obfuscation Guided by Semantic-Aware Attribution Maps}.
\newblock \bibinfo{journal}{\emph{IEEE Transactions on Information Forensics and Security}}  \bibinfo{volume}{18} (\bibinfo{year}{2023}), \bibinfo{pages}{3632--3646}.
\newblock
\urldef\tempurl%
\url{https://doi.org/10.1109/TIFS.2023.3282384}
\showDOI{\tempurl}


\bibitem[Maximov et~al\mbox{.}(2020)]%
        {Maximov2020CIAGAN}
\bibfield{author}{\bibinfo{person}{Maxim Maximov}, \bibinfo{person}{Ismail Elezi}, {and} \bibinfo{person}{Laura Leal-Taix{\'e}}.} \bibinfo{year}{2020}\natexlab{}.
\newblock \showarticletitle{{CIAGAN}: Conditional Identity Anonymization Generative Adversarial Networks}. In \bibinfo{booktitle}{\emph{Proceedings of the IEEE/CVF Conference on Computer Vision and Pattern Recognition (CVPR)}}. \bibinfo{pages}{5447--5456}.
\newblock


\bibitem[McPherson et~al\mbox{.}(2016)]%
        {McPherson2016}
\bibfield{author}{\bibinfo{person}{Richard McPherson}, \bibinfo{person}{Reza Shokri}, {and} \bibinfo{person}{Vitaly Shmatikov}.} \bibinfo{year}{2016}\natexlab{}.
\newblock \bibinfo{title}{Defeating Image Obfuscation with Deep Learning}.
\newblock \bibinfo{howpublished}{arXiv:1609.00408}.
\newblock


\bibitem[Meden et~al\mbox{.}(2023)]%
        {Meden2023ControllablePrivacy}
\bibfield{author}{\bibinfo{person}{Bla{\v{z}} Meden}, \bibinfo{person}{Manfred Gonzalez-Hernandez}, \bibinfo{person}{Peter Peer}, {and} \bibinfo{person}{Vitomir {\v{S}}truc}.} \bibinfo{year}{2023}\natexlab{}.
\newblock \showarticletitle{Face Deidentification with Controllable Privacy Protection}.
\newblock \bibinfo{journal}{\emph{Image and Vision Computing}}  \bibinfo{volume}{134} (\bibinfo{year}{2023}), \bibinfo{pages}{104678}.
\newblock
\urldef\tempurl%
\url{https://doi.org/10.1016/j.imavis.2023.104678}
\showDOI{\tempurl}


\bibitem[Moosavi~Khorzooghi and Nilizadeh(2023)]%
        {Khorzooghi2023StyleGANDeID}
\bibfield{author}{\bibinfo{person}{Seyyed Mohammad~Sadegh Moosavi~Khorzooghi} {and} \bibinfo{person}{Shirin Nilizadeh}.} \bibinfo{year}{2023}\natexlab{}.
\newblock \showarticletitle{Examining {StyleGAN} as a Utility-Preserving Face De-identification Method}.
\newblock \bibinfo{journal}{\emph{Proceedings on Privacy Enhancing Technologies}} \bibinfo{volume}{2023}, \bibinfo{number}{4} (\bibinfo{year}{2023}).
\newblock


\bibitem[Moosavi~Khorzooghi et~al\mbox{.}(2026)]%
        {Khorzooghi2026FairDeFace}
\bibfield{author}{\bibinfo{person}{Seyyed Mohammad~Sadegh Moosavi~Khorzooghi}, \bibinfo{person}{Poojitha Thota}, \bibinfo{person}{Mohit Singhal}, \bibinfo{person}{Abolfazl Asudeh}, \bibinfo{person}{Gautam Das}, {and} \bibinfo{person}{Shirin Nilizadeh}.} \bibinfo{year}{2026}\natexlab{}.
\newblock \showarticletitle{Unequal Privacy: Auditing Demographic Bias Vulnerabilities in Visual Protection Systems}. In \bibinfo{booktitle}{\emph{Proceedings of the ACM Asia Conference on Computer and Communications Security}}.
\newblock


\bibitem[Newton et~al\mbox{.}(2005)]%
        {Newton2005}
\bibfield{author}{\bibinfo{person}{Elaine~M. Newton}, \bibinfo{person}{Latanya Sweeney}, {and} \bibinfo{person}{Bradley~A. Malin}.} \bibinfo{year}{2005}\natexlab{}.
\newblock \showarticletitle{Preserving Privacy by De-Identifying Face Images}.
\newblock \bibinfo{journal}{\emph{IEEE Transactions on Knowledge and Data Engineering}} \bibinfo{volume}{17}, \bibinfo{number}{2} (\bibinfo{year}{2005}), \bibinfo{pages}{232--243}.
\newblock
\urldef\tempurl%
\url{https://doi.org/10.1109/TKDE.2005.32}
\showDOI{\tempurl}


\bibitem[Patashnik et~al\mbox{.}(2021)]%
        {Patashnik2021StyleCLIP}
\bibfield{author}{\bibinfo{person}{Or Patashnik}, \bibinfo{person}{Zongze Wu}, \bibinfo{person}{Eli Shechtman}, \bibinfo{person}{Daniel Cohen-Or}, {and} \bibinfo{person}{Dani Lischinski}.} \bibinfo{year}{2021}\natexlab{}.
\newblock \showarticletitle{StyleCLIP: Text-Driven Manipulation of {StyleGAN} Imagery}. In \bibinfo{booktitle}{\emph{Proceedings of the IEEE/CVF International Conference on Computer Vision (ICCV)}}. \bibinfo{pages}{2085--2094}.
\newblock


\bibitem[Redmon et~al\mbox{.}(2016)]%
        {Redmon2016YOLO}
\bibfield{author}{\bibinfo{person}{Joseph Redmon}, \bibinfo{person}{Santosh Divvala}, \bibinfo{person}{Ross Girshick}, {and} \bibinfo{person}{Ali Farhadi}.} \bibinfo{year}{2016}\natexlab{}.
\newblock \showarticletitle{You Only Look Once: Unified, Real-Time Object Detection}. In \bibinfo{booktitle}{\emph{Proceedings of the IEEE Conference on Computer Vision and Pattern Recognition (CVPR)}}. \bibinfo{pages}{779--788}.
\newblock


\bibitem[Richardson et~al\mbox{.}(2021)]%
        {Richardson2021pSp}
\bibfield{author}{\bibinfo{person}{Elad Richardson}, \bibinfo{person}{Yuval Alaluf}, \bibinfo{person}{Or Patashnik}, \bibinfo{person}{Yotam Nitzan}, \bibinfo{person}{Yaniv Azar}, \bibinfo{person}{Stav Shapiro}, {and} \bibinfo{person}{Daniel Cohen-Or}.} \bibinfo{year}{2021}\natexlab{}.
\newblock \showarticletitle{Encoding in Style: A {StyleGAN} Encoder for Image-to-Image Translation}. In \bibinfo{booktitle}{\emph{Proceedings of the IEEE/CVF Conference on Computer Vision and Pattern Recognition (CVPR)}}. \bibinfo{pages}{2287--2296}.
\newblock


\bibitem[Robinson et~al\mbox{.}(2023)]%
        {Robinson2023BFW}
\bibfield{author}{\bibinfo{person}{Joseph~P. Robinson}, \bibinfo{person}{Can Qin}, \bibinfo{person}{Yann Henon}, \bibinfo{person}{Samson Timoner}, {and} \bibinfo{person}{Yun Fu}.} \bibinfo{year}{2023}\natexlab{}.
\newblock \showarticletitle{Balancing Biases and Preserving Privacy on Balanced Faces in the Wild}.
\newblock \bibinfo{journal}{\emph{IEEE Transactions on Image Processing}}  \bibinfo{volume}{32} (\bibinfo{year}{2023}), \bibinfo{pages}{4365--4377}.
\newblock
\urldef\tempurl%
\url{https://doi.org/10.1109/TIP.2023.3282837}
\showDOI{\tempurl}


\bibitem[Rosenberg et~al\mbox{.}(2023)]%
        {Rosenberg2023FairnessObfuscation}
\bibfield{author}{\bibinfo{person}{Harrison Rosenberg}, \bibinfo{person}{Brian Tang}, \bibinfo{person}{Kassem Fawaz}, {and} \bibinfo{person}{Somesh Jha}.} \bibinfo{year}{2023}\natexlab{}.
\newblock \showarticletitle{Fairness Properties of Face Recognition and Obfuscation Systems}. In \bibinfo{booktitle}{\emph{Proceedings of the USENIX Security Symposium}}.
\newblock


\bibitem[Serengil and Ozpinar(2020)]%
        {Serengil2020DeepFace}
\bibfield{author}{\bibinfo{person}{Sefik~Ilkin Serengil} {and} \bibinfo{person}{Alper Ozpinar}.} \bibinfo{year}{2020}\natexlab{}.
\newblock \showarticletitle{LightFace: A Hybrid Deep Face Recognition Framework}. In \bibinfo{booktitle}{\emph{Proceedings of the Innovations in Intelligent Systems and Applications Conference}}.
\newblock


\bibitem[Shaheryar et~al\mbox{.}(2024)]%
        {Shaheryar2024IDDiffuse}
\bibfield{author}{\bibinfo{person}{Muhammad Shaheryar}, \bibinfo{person}{Jong~Taek Lee}, {and} \bibinfo{person}{Soon~Ki Jung}.} \bibinfo{year}{2024}\natexlab{}.
\newblock \showarticletitle{IDDiffuse: Dual-Conditional Diffusion Model for Enhanced Facial Image Anonymization}. In \bibinfo{booktitle}{\emph{Proceedings of the Asian Conference on Computer Vision}}. \bibinfo{pages}{4017--4033}.
\newblock


\bibitem[Shan et~al\mbox{.}(2020)]%
        {Shan2020Fawkes}
\bibfield{author}{\bibinfo{person}{Shawn Shan}, \bibinfo{person}{Emily Wenger}, \bibinfo{person}{Jiayun Zhang}, \bibinfo{person}{Huiying Li}, \bibinfo{person}{Haitao Zheng}, {and} \bibinfo{person}{Ben~Y. Zhao}.} \bibinfo{year}{2020}\natexlab{}.
\newblock \showarticletitle{Fawkes: Protecting Privacy against Unauthorized Deep Learning Models}. In \bibinfo{booktitle}{\emph{Proceedings of the USENIX Security Symposium}}. \bibinfo{pages}{1589--1604}.
\newblock


\bibitem[Shen et~al\mbox{.}(2020)]%
        {Shen2020InterFaceGAN}
\bibfield{author}{\bibinfo{person}{Yujun Shen}, \bibinfo{person}{Jinjin Gu}, \bibinfo{person}{Xiaoou Tang}, {and} \bibinfo{person}{Bolei Zhou}.} \bibinfo{year}{2020}\natexlab{}.
\newblock \showarticletitle{Interpreting the Latent Space of {GAN}s for Semantic Face Editing}. In \bibinfo{booktitle}{\emph{Proceedings of the IEEE/CVF Conference on Computer Vision and Pattern Recognition (CVPR)}}. \bibinfo{pages}{9243--9252}.
\newblock


\bibitem[Tov et~al\mbox{.}(2021)]%
        {Tov2021e4e}
\bibfield{author}{\bibinfo{person}{Omer Tov}, \bibinfo{person}{Yuval Alaluf}, \bibinfo{person}{Yotam Nitzan}, \bibinfo{person}{Or Patashnik}, {and} \bibinfo{person}{Daniel Cohen-Or}.} \bibinfo{year}{2021}\natexlab{}.
\newblock \showarticletitle{Designing an Encoder for {StyleGAN} Image Manipulation}.
\newblock \bibinfo{journal}{\emph{ACM Transactions on Graphics}} \bibinfo{volume}{40}, \bibinfo{number}{4} (\bibinfo{year}{2021}), \bibinfo{pages}{133:1--133:14}.
\newblock


\bibitem[Wang et~al\mbox{.}(2019)]%
        {Wang2019RFW}
\bibfield{author}{\bibinfo{person}{Mei Wang}, \bibinfo{person}{Weihong Deng}, \bibinfo{person}{Jiani Hu}, \bibinfo{person}{Xunqiang Tao}, {and} \bibinfo{person}{Yaohai Huang}.} \bibinfo{year}{2019}\natexlab{}.
\newblock \showarticletitle{Racial Faces in-the-Wild: Reducing Racial Bias by Information Maximization Adaptation Network}. In \bibinfo{booktitle}{\emph{Proceedings of the IEEE/CVF International Conference on Computer Vision (ICCV)}}. \bibinfo{pages}{692--702}.
\newblock


\end{thebibliography}

\appendix
\appendix

\section{Supplementary Methodology Details}
\label{app:methodology}

\subsection{Dataset curation and high-quality subset construction}
\label{app:data_curation}

This appendix provides additional details on the dataset curation pipeline used to reduce nuisance variation and support race--gender subgroup analysis.

Beyond scale, the experiments require high visual quality. Face editing and obfuscation pipelines, as well as downstream tools such as face detectors, embedding models, and attribute estimators, assume that faces are sharp, detectable, and not heavily occluded. If the dataset contains many low-quality images, observed differences may reflect blur, occlusion, or framing artifacts rather than the behavior of the editing method itself. Prior analysis showed that BFW contains a substantial fraction of low-quality samples, making it less suitable as the base dataset for controlled experiments~\cite{Khorzooghi2026FairDeFace}. Therefore, we use RFW, which provides stronger identity coverage and race annotations, although it does not include gender labels~\cite{Wang2019RFW}.

To enable subgroup reporting at the race--gender level, the race-labeled dataset is augmented with gender predictions from an external classifier trained on FairFace~\cite{Karkkainen2021FairFace}.\footnote{We use the FairFace gender classifier (\texttt{dima806/fairface\_\allowbreak gender\_\allowbreak image\_\allowbreak detection}).} For each image, the predicted \emph{argmax} class is used as the gender label, and the predicted posterior is treated as a confidence score. To reduce annotation noise, only images with gender confidence at least $\tau_g=0.95$ are retained. Each retained image is assigned to a race--gender bucket using its original race label and inferred gender. After this confidence filtering stage, 37{,}588 images remain, while 3{,}019 images are excluded due to low-confidence gender predictions. The resulting bucket statistics are shown in Table~\ref{tab:rfw_bucket_dist_pre}.

\begin{table}[H]
\centering
\caption{Race--gender distribution after confidence filtering ($\tau_g=0.95$).}
\label{tab:rfw_bucket_dist_pre}
\resizebox{\columnwidth}{!}{%
\begin{tabular}{lrrrr}
\toprule
Bucket & \#Images & \#IDs(all) & \#IDs($\ge2$ imgs) & Avg imgs/ID \\
\midrule
Asian\_Females & 3{,}275 & 995  & 878  & 3.29 \\
Asian\_Males   & 5{,}248 & 1{,}546 & 1{,}434 & 3.39 \\
Black\_Females & 378   & 153  & 120  & 2.47 \\
Black\_Males   & 9{,}480 & 2{,}854 & 2{,}788 & 3.32 \\
Indian\_Females& 3{,}015 & 942  & 884  & 3.20 \\
Indian\_Males  & 6{,}659 & 2{,}071 & 1{,}982 & 3.22 \\
White\_Females & 2{,}927 & 934  & 870  & 3.13 \\
White\_Males   & 6{,}606 & 2{,}046 & 1{,}965 & 3.23 \\
\midrule
\textbf{Total} & \textbf{37{,}588} & \textbf{11{,}541} & \textbf{10{,}921} & -- \\
\bottomrule
\end{tabular}%
}
\end{table}

A second stage constructs a high-quality subset designed to prioritize sharp, unobstructed, and well-centered faces. Each image is processed with MTCNN face detection and subjected to strict filtering criteria: (i) best-face detection probability at least $\tau_d=0.97$, (ii) no additional strong faces, using a second-face threshold of $0.90$ and a maximum of one strong face, (iii) minimum face width and height of 110 pixels and minimum face-area ratio of $0.06$, (iv) face-center proximity tolerance of $0.35$, (v) brightness bounds based on mean grayscale intensity in $[50,210]$, and (vi) a sharpness threshold based on Laplacian variance of at least $\tau_s=140$.

For images that pass these gates, an additional robustness-based quality score is computed using VGGFace2-pretrained InceptionResnetV1 embeddings. For each image, $m=60$ stochastic embeddings are generated by randomly masking embedding dimensions with drop probability $p=0.5$. The mean pairwise distance among these embeddings is then mapped through a sigmoid to obtain a SER-FIQ-like robustness score. This robustness score is combined with image sharpness:
\begin{equation}
0.75 \times \mathrm{SER} + 0.25 \times \log(\mathrm{sharpness}).
\end{equation}
The top-$K$ images per identity within each bucket are selected, with default $K=2$. The full selection pipeline is executed in parallel across four GPUs.

Across all buckets, this procedure selects 22{,}316 images from 11{,}517 bucket--identity groups. Because strict gating may reject some samples, not every identity contributes two retained images: 718 identities have only one selected image. When identities with fewer than two selected images are pruned, the final high-quality subset contains 21{,}598 images from 10{,}799 identities. The post-selection statistics are reported in Table~\ref{tab:rfw_bucket_dist_post}.

\begin{table}[t]
\centering
\caption{Bucket statistics after high-quality selection. ``Selected'' counts reflect top-$K$ per identity with strict gating; ``after prune'' removes identities with fewer than 2 images.}
\label{tab:rfw_bucket_dist_post}
\resizebox{\columnwidth}{!}{%
\begin{tabular}{lrrrrr}
\toprule
Bucket & \#IDs(all) & \#IDs($\ge2$ imgs) & \#Imgs selected & \#Imgs after prune & Avg imgs/ID (after) \\
\midrule
Asian\_Females & 993   & 871   & 1{,}864 & 1{,}742 & 2.00 \\
Asian\_Males   & 1{,}542 & 1{,}416 & 2{,}958 & 2{,}832 & 2.00 \\
Black\_Females & 151   & 118   & 269   & 236   & 2.00 \\
Black\_Males   & 2{,}853 & 2{,}757 & 5{,}610 & 5{,}514 & 2.00 \\
Indian\_Females& 940   & 876   & 1{,}816 & 1{,}752 & 2.00 \\
Indian\_Males  & 2{,}067 & 1{,}957 & 4{,}024 & 3{,}914 & 2.00 \\
White\_Females & 930   & 858   & 1{,}788 & 1{,}716 & 2.00 \\
White\_Males   & 2{,}041 & 1{,}946 & 3{,}987 & 3{,}892 & 2.00 \\
\midrule
\textbf{Total} & \textbf{11{,}517} & \textbf{10{,}799} & \textbf{22{,}316} & \textbf{21{,}598} & -- \\
\bottomrule
\end{tabular}%
}
\end{table}

From this high-quality pool, we construct the balanced 1,600-image Subset100
using the group quotas described in Section~\ref{subsec:dataset-selection}.
We then visually review the operational binary gender assignment for every
retained image and find no disagreement with the classifier output. This check
establishes consistency with the evaluation taxonomy and visible presentation;
it does not treat visually inferred binary gender as a complete or definitive
description of personal identity.

\subsection{Nullspace projection derivation}
\label{app:nullspace_derivation}

This section derives the projection operator used to remove protected attribute components from candidate edit directions.

Let the columns of $U\in\mathbb{R}^{d\times k}$ be the protected-attribute directions. For a proposal $v\in\mathbb{R}^d$, we seek its closest vector orthogonal to all protected directions:
\begin{equation}
  \min_{e\in\mathbb{R}^d}\ \frac{1}{2}\|e-v\|_2^2
  \quad\text{s.t.}\quad U^\top e = 0.
  \label{eq:app-proj-problem}
\end{equation}
The Lagrangian is
\begin{equation}
  \mathcal{L}(e,\lambda)
  =
  \frac{1}{2}\|e-v\|_2^2
  +
  \lambda^\top U^\top e .
\end{equation}
Stationarity with respect to $e$ gives
\begin{equation}
  e-v+U\lambda=0,
\end{equation}
and therefore
\begin{equation}
  e = v-U\lambda .
\end{equation}
Imposing feasibility gives
\begin{equation}
  U^\top(v-U\lambda)=0,
\end{equation}
which yields
\begin{equation}
  (U^\top U)\lambda = U^\top v.
\end{equation}
If $U$ has full column rank, then
\begin{equation}
  \lambda=(U^\top U)^{-1}U^\top v.
\end{equation}
Substituting this into $e=v-U\lambda$ gives
\begin{equation}
  e
  =
  \left(I-U(U^\top U)^{-1}U^\top\right)v.
\end{equation}
Thus, the orthogonal projector onto the nullspace of $U^\top$ is
\begin{equation}
  P_\perp
  =
  I-U(U^\top U)^{-1}U^\top .
  \label{eq:app-nullspace-projector}
\end{equation}
When $U$ is not full rank, we replace the inverse with the Moore--Penrose pseudoinverse:
\begin{equation}
  P_\perp
  =
  I-U(U^\top U)^{\dagger}U^\top .
\end{equation}
The normalized projected direction is
\begin{equation}
  d
  =
  \frac{P_\perp v}{\|P_\perp v\|_2}.
\end{equation}

For numerical stability, we use the thin QR form. If $U=QR$, where $Q^\top Q=I_k$, then
\begin{equation}
  U(U^\top U)^{-1}U^\top
  =
  QR(R^\top Q^\top Q R)^{-1}R^\top Q^\top .
\end{equation}
Since $Q^\top Q=I_k$, this becomes
\begin{equation}
  QR(R^\top R)^{-1}R^\top Q^\top
  =
  QQ^\top .
\end{equation}
Therefore,
\begin{equation}
  P_\perp
  =
  I-QQ^\top .
  \label{eq:app-qr-projector}
\end{equation}
In implementation, we compute the projected direction as
\begin{equation}
  d = v-Q(Q^\top v),
\end{equation}
followed by normalization.

\subsection{Race boundary mining and calibration}
\label{app:race_boundary_mining}

The proposed method requires latent directions corresponding to protected attributes. For gender, we use a learned gender boundary. For race, we re-estimate StyleGAN race directions using a YOLO-based race oracle~\cite{Redmon2016YOLO,Jocher2023YOLO} so that the protected directions match the four-way taxonomy used in our evaluation: \emph{African}, \emph{Asian}, \emph{Caucasian}, and \emph{Indian}. This is important because public latent-direction repositories may not include all groups used in our evaluation or may use different label definitions.

We generate images from StyleGAN2-FFHQ over a large range of seeds~\cite{Karras2020StyleGAN2}. For each seed, we save the rendered image and its corresponding single-$W$ latent vector. Each generated image is classified by a YOLO11-L four-way race classifier. A seed is retained only if the maximum race probability exceeds the confidence threshold $\tau_{\mathrm{conf}}=0.95$. This produces high-confidence oracle-labeled latent samples for each race.

Rather than sampling seeds randomly, we scan a contiguous seed range and shard the process across four GPUs. The final retained pools are balanced across race categories. However, Indian seeds required scanning substantially more generated samples to obtain the same number of high-confidence examples, suggesting that high-confidence Indian-looking faces are rarer in the StyleGAN2-FFHQ generation space.

To reduce oracle calls, we use a two-stage mining strategy. In the warm-up stage, we scan seeds sequentially and use YOLO alone until at least 500 high-confidence samples are collected for each race. We then train four one-vs-rest linear SVMs in $W$ space: African vs. rest, Asian vs. rest, Caucasian vs. rest, and Indian vs. rest. In the main mining stage, each new latent is first evaluated by the current SVMs. If the seed is predicted with large margin to belong to a race pool that is already full, it is discarded without calling YOLO. Otherwise, YOLO is called and the sample is retained if its top-1 confidence is at least $0.95$. Once Asian and Caucasian pools saturate, we additionally train a binary SVM separating ``African or Indian'' from ``Asian or Caucasian'' and use it to focus later YOLO calls on the rarer remaining classes.

Using the mined seeds, we train linear one-vs-rest SVMs in single-$W$ space. Each SVM produces a normal vector that defines a latent race boundary. The resulting directions are used as protected race directions during constrained editing. These boundaries are not treated as perfect demographic classifiers; instead, they provide approximate semantic directions whose components can be removed from identity-changing edits.

\begin{table}[t]
  \centering
  \caption{Accuracy (\%) of StyleGAN race SVMs trained on high-confidence seeds. Rows correspond to different evaluation sets. Columns report overall and per-race accuracy.}
  \label{tab:app-race-svm-eval}
  \begin{tabular}{lccccc}
    \toprule
    Evaluation set & Overall & Afr & Asi & Cau & Ind \\
    \midrule
    $\mathcal{E}_{\text{bal}}$ & 72.4 & 77.5 & 77.2 & 76.2 & 58.8 \\
    $\mathcal{E}_{\text{bal}}^{0.95}$ & 90.0 & 91.2 & 91.1 & 89.4 & 81.7 \\
    $\mathcal{E}_{\text{bal}}^{0.95,500}$ & 89.3 & 91.6 & 93.6 & 93.2 & 78.6 \\
    \bottomrule
  \end{tabular}%
\end{table}

Table~\ref{tab:app-race-svm-eval} shows that the learned race SVMs agree much more strongly with the YOLO oracle in the high-confidence region. Overall accuracy rises from 72.4\% on an unfiltered balanced set to 90.0\% on the high-confidence subset. This suggests that the linear boundaries are most reliable away from the oracle's decision boundary.

\subsection{Boundary evaluation on Subset100}
\label{app:subset100_boundary_eval}

To validate the learned demographic boundaries on the latent distribution used for editing, we evaluate each boundary direction on a balanced latent set derived from \texttt{Subset100}. This set contains eight demographic groups: Black, White, Asian, and Indian crossed with Male and Female. Each group contains 200 samples, for a total of 1600 latent vectors.

For each boundary direction $\mathbf{u}$, we compute the signed score
\begin{equation}
s(\mathbf{w}) = \mathbf{w}^\top \mathbf{u}.
\end{equation}
Each race boundary is evaluated as a one-vs-rest classifier. For example, \texttt{race\_black\_svm} is expected to assign positive scores to Black male and Black female samples and negative scores to all other samples. The gender boundary is evaluated as Male vs. Female. Classification is performed using the zero threshold $\hat{y}=\mathbb{1}[s(\mathbf{w})\geq 0]$. When a boundary orientation is inverted, we also evaluate the flipped direction and report the orientation with higher accuracy.

\begin{table}[t]
\centering
\setlength{\tabcolsep}{5pt}
\caption{Overall boundary accuracy on \texttt{Subset100} ($1600$ latents).}
\label{tab:app-subset100-boundary-accuracy}
\begin{tabular}{lccccc}
\toprule
Boundary & N & Acc. & Flip? & $\mu_{\text{pos}}$ & $\mu_{\text{neg}}$ \\
\midrule
gender            & 1600 & 77\% & NO & 0.8091 & $-1.2769$ \\
race\_black        & 1600 & 80\% & NO & 0.2170 & $-1.4529$ \\
race\_white        & 1600 & 67\% & NO & 0.8133 & $-0.3497$ \\
race\_asian        & 1600 & 67\% & NO & 0.8174 & $-0.5079$ \\
race\_black\_svm   & 1600 & 84\% & NO & 0.3193 & $-1.8627$ \\
race\_indian\_svm  & 1600 & 68\% & NO & 0.5277 & $-0.7936$ \\
race\_white\_svm   & 1600 & 73\% & NO & 0.2374 & $-0.9731$ \\
race\_asian\_svm   & 1600 & 63\% & NO & 1.2260 & $-0.2078$ \\
\bottomrule
\end{tabular}%
\end{table}

Table~\ref{tab:app-subset100-boundary-accuracy} shows that the boundaries are useful but approximate. This supports their use as protected directions while explaining why preservation of their linear scores does not guarantee image-domain demographic preservation.

\subsection{Edited dataset construction details}
\label{app:edited_dataset_construction}

\begin{figure}[t]
    \centering
    \includegraphics[width=0.95\linewidth]{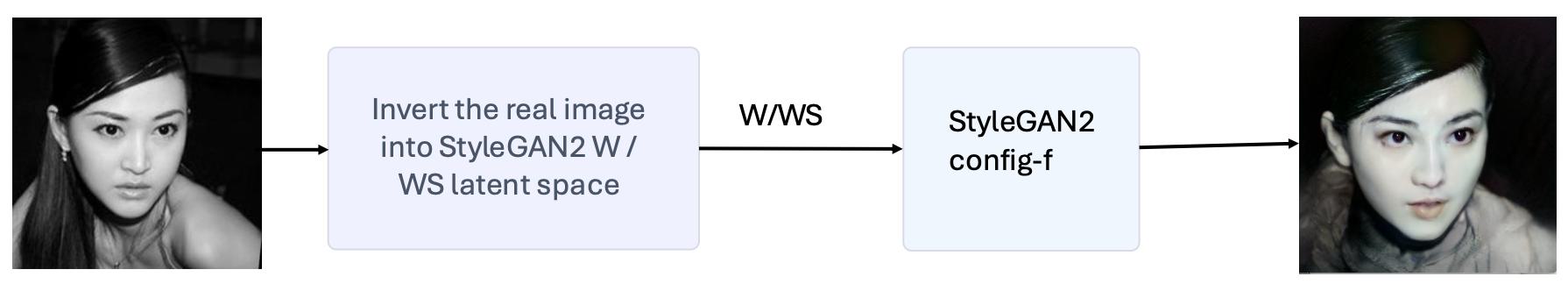}
    \caption{Each real face is projected into a single-\(W\) StyleGAN2 latent
    representation. The latent is tiled to WS only for layer-selective editing.}
    \label{fig:inversion-example}
\end{figure}

Each source image is represented by an inverted single-$W$ latent vector $w_0\in\mathbb{R}^{512}$. The latent vectors are stored using the same demographic, identity, and image folder structure as the source images. For synthesis, $w_0$ is tiled into a per-layer StyleGAN2 style tensor $ws_0\in\mathbb{R}^{18\times512}$.

All edited datasets include gender in the protected set. We evaluate two protected-set regimes. In the single-race regime, the protected set is
\begin{equation}
\mathcal{A}=\{\text{gender}, r\},
\end{equation}
where $r$ is one selected one-vs-rest race boundary. In the all-races regime, the protected set is
\begin{equation}
\mathcal{A}=\{\text{gender}\}\cup\{r_1,\ldots,r_m\},
\end{equation}
where all race boundaries from a chosen boundary family are protected simultaneously.

All edits are performed only on the WS tail. We freeze layers $0{:}3$ and edit layers $4{:}17$. The coarse layers are frozen to help retain pose, layout, and broad facial structure, while the tail layers provide enough flexibility for identity-changing edits.

For each source file and protected-set regime, we generate deterministic candidate directions. The random seed is derived from the relative file path and candidate index. This ensures that the same proposal directions are reused across movement budgets and experimental variants. For candidate $k$, we sample a Gaussian proposal $v_k$ in the flattened WS-tail space, project it into the protected nullspace, and normalize:
\begin{equation}
d_k = \frac{P_\perp v_k}{\|P_\perp v_k\|_2}.
\end{equation}
Using deterministic candidates makes comparisons across movement budgets attributable to edit strength rather than to different sampled directions.

For each projected direction, we generate a tail-only latent walk with total movement budget $\Delta$ and step count $T$. The step size is $\eta=\Delta/T$. We sweep multiple values of $\Delta$ and, in some experiments, multiple values of $T$. The final edited image is rendered from the final latent after the tail walk.

In some runs, we add a vertical pre-step along a selected race boundary before the projected parallel walk. This step is intended to increase margin from the selected race boundary and strengthen privacy. Because the vertical step is not projected into the protected nullspace, it is not guaranteed to preserve the protected attribute score. Therefore, these variants are evaluated empirically and treated as privacy-strengthening variants rather than purely nullspace-preserving edits.

Edited datasets differ only by boundary family, protected-set regime, candidate index, movement budget $\Delta$, step count $T$, and whether vertical push is used. All edited datasets preserve the original relative folder structure and filenames to simplify paired evaluation.

\subsection{StyleMix baseline details}
\label{app:stylemix_baseline}

\begin{figure}[t]
    \centering
    \includegraphics[width=\columnwidth]{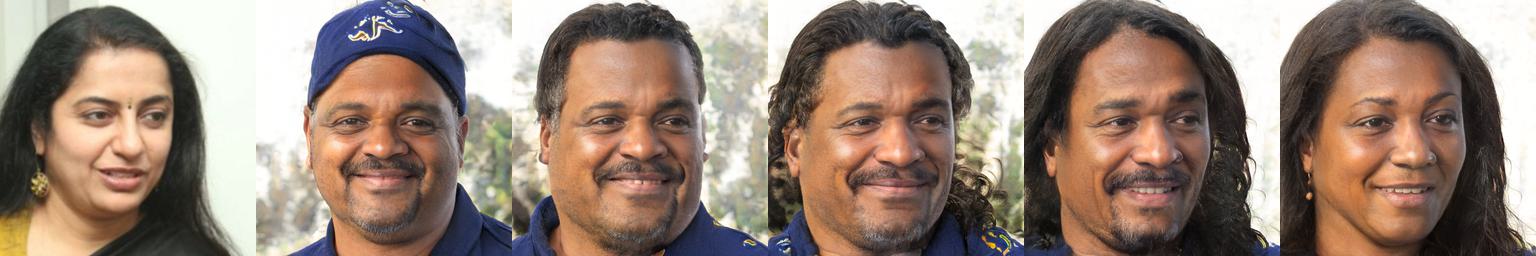}
    \caption{StyleMix 0--\(K\) baseline. The original image is mixed with a
    deterministic seed identity by inheriting layers \(0{:}K\) from the source
    and the remaining layers from the seed.}
    \label{fig:stylemix-panel}
\end{figure}

We use StyleGAN0--$K$ layer inheritance as an unconstrained generative baseline. The goal is to compare our demographic-preserving edits against a standard StyleGAN-based identity-transformation approach that does not enforce protected-attribute constraints.

Let $L=18$ be the number of StyleGAN2 synthesis layers. Given an inverted source latent $w$, we tile it into
\begin{equation}
\mathrm{ws}_{\mathrm{orig}}=\mathrm{tile}(w)\in\mathbb{R}^{L\times512}.
\end{equation}
For each source image, we generate a deterministic auxiliary identity. The auxiliary seed is derived from the image's relative path:
\begin{equation}
s=\mathrm{SHA256}(\mathrm{rel\_path}\,\|\,\mathrm{seed\_base}) \bmod 2^{32}.
\end{equation}
This seed is used to sample $z\sim\mathcal{N}(0,I)$, which is mapped through the StyleGAN2 mapping network to obtain $\mathrm{ws}_{\mathrm{seed}}$.

For $K\in\{2,3,4,5\}$, we define the layer-inheritance operator
\begin{equation}
\mathrm{Mix}_K(\mathrm{ws}_{\mathrm{orig}},\mathrm{ws}_{\mathrm{seed}})[\ell]
=
\begin{cases}
\mathrm{ws}_{\mathrm{orig}}[\ell], & \ell \le K,\\
\mathrm{ws}_{\mathrm{seed}}[\ell], & \ell > K.
\end{cases}
\end{equation}
The edited image is then rendered as
\begin{equation}
I_K = G_{\mathrm{synth}}\!\left(\mathrm{Mix}_K(\mathrm{ws}_{\mathrm{orig}},\mathrm{ws}_{\mathrm{seed}})\right).
\end{equation}

This baseline is optimization-free and reproducible. For each source image, we save the deterministic seed image and the four layer-inheritance outputs corresponding to $K\in\{2,3,4,5\}$. Since StyleMix replaces later layers with styles from the auxiliary identity, it can produce strong identity change. However, because it does not constrain protected attributes, the output may inherit race or gender cues from the auxiliary seed.

\subsection{Face++ query collection and logging}
\label{app:facepp_collection}

Face++ queries are rate-limited and may fail if requests are sent too frequently. To make black-box verification reproducible and robust, we implement throttled request scheduling, key rotation, retry logic, and structured logging.

Each Face++ request compares a pair of images and returns a confidence score. We store the raw confidence score, the API-provided operating-point thresholds, request metadata, request time, method setting, demographic label, and pairing scenario. Transient failures such as rate-limit responses are retried with exponential backoff. Permanent failures, such as no detected face, are recorded in a separate failure log and excluded from successful-pair summaries.

All Face++ comparisons are saved as CSV rows. Each row includes the demographic subgroup, source identity, image path, transformed image path, method name, candidate index if applicable, scenario identifier, confidence score, threshold, and binary success indicator. This structured logging allows the same raw API outputs to be reused for OSR computation, subgroup fairness analysis, and OSR--TNR rank-agreement analysis.

\subsection{Additional implementation notes}
\label{app:implementation_notes}

All StyleGAN2-based rendering uses fixed FFHQ weights with noise randomization disabled. Images are rendered in uint8 sRGB format. All methods preserve the original relative folder structure, allowing pair construction by demographic group, identity folder, and filename stem.

For privacy evaluation, the main cross-photo same-identity setting compares each obfuscated image to a different image of the same identity. This avoids relying on the exact source frame and better approximates a realistic verification threat model in which an attacker may have another reference photo of the same person. Recognizer-only TNR baselines are constructed using different-identity pairs from the same demographic group, allowing OSR patterns to be interpreted relative to within-demographic impostor behavior.

\section{Supplementary Results and Audits}
\label{app:supplementary-results}

\subsection{BFW evaluation-set construction}
\label{app:bfw-construction}

BFW contains 20,000 images from 800 identities across eight race--gender
groups~\cite{Robinson2023BFW}. We first process images 1--10 for every
identity. Of 8,000 source--reconstruction pairs, 3,597 pass the automatic
race/gender consistency filters and 1,388 pass human review for reconstruction
quality and visible consistency. A targeted second pass processes images
11--20 for the 214 identities with fewer than two retained first-pass images;
626 of 2,140 candidates pass the automatic filter and 276 pass human review.
Table~\ref{tab:app-bfw-attrition} records the complete demographic-wise
attrition across both passes. All 1,664
human-retained paths were audited against the classifier-retained and candidate
sets, with no unexpected paths or byte mismatches.

\begin{table}[t]
\centering
\caption{BFW construction attrition by demographic, aggregated across both
passes. Automatic exclusions equal attempted minus classifier-kept images;
human exclusions equal classifier-kept minus human-kept images. Eligible
identities have at least two human-approved images.}
\label{tab:app-bfw-attrition}
 \resizebox{\columnwidth}{!}{%
\begin{tabular}{lrrrrrr}
\toprule
 &  & Classifier  & Automatic  & Human  & Human  & Eligible \\
Demographic & Attempted &  kept &  excluded &  kept &  excluded &  IDs \\
\midrule
Asian females  & 1,150 & 565 & 585   & 219 & 346 & 97 \\
Asian males    & 1,270 & 512 & 758   & 232 & 280 & 93 \\
Black females  & 1,400 & 364 & 1,036 & 202 & 162 & 84 \\
Black males    & 1,210 & 615 & 595   & 205 & 410 & 90 \\
Indian females & 1,220 & 457 & 763   & 211 & 246 & 89 \\
Indian males   & 1,310 & 354 & 956   & 185 & 169 & 82 \\
White females  & 1,190 & 527 & 663   & 200 & 327 & 91 \\
White males    & 1,390 & 829 & 561   & 210 & 619 & 88 \\
\midrule
Total          & 10,140 & 4,223 & 5,917 & 1,664 & 2,559 & 714 \\
\bottomrule
\end{tabular}
}
\end{table}

After merging passes, 714 identities have at least two approved images.
Indian males are the limiting group with 82 eligible identities, so we select
82 identities per group by fixed-seed SHA-256 ordering and retain exactly two
images per identity, yielding an initial 656-identity cohort. The subsequent
cross-dataset overlap audit conservatively excludes 25 BFW identities; every
reported BFW result is recomputed on the final 631-identity cohort (1,262
source--output comparisons). This is a selective pipeline-compatible subset:
successful detection, alignment, inversion, demographic consistency, and human
approval are prerequisites, so it is not representative of all BFW images.

\subsection{Baseline subgroup diagnostics}
\label{app:baseline-subgroups}

Table~\ref{tab:app-baseline-subgroups} gives the subgroup values underlying
the aggregate DP2 and CIAGAN comparison. R/G are paired original--output
prediction agreements; OSR is conditional on valid ArcFace comparisons.
Coverage varies by method and group and is summarized in the main text.

\begin{table}[t]
\centering
\caption{DP2 and CIAGAN subgroup ArcFace OSR and paired race/gender
preservation (\%).}
\label{tab:app-baseline-subgroups}
 \resizebox{\columnwidth}{!}{%
\begin{tabular}{llrrr@{\hspace{12pt}}rrr}
\toprule
Dataset & Group & \multicolumn{3}{c}{DeepPrivacy2} & \multicolumn{3}{c}{CIAGAN} \\
\cmidrule(lr){3-5}\cmidrule(lr){6-8}
& & OSR & R & G & OSR & R & G \\
\midrule
BFW & AF & 97.37 & 38.46 & 89.74 & 98.66 & 79.47 & 87.42 \\
    & AM & 99.39 & 22.56 & 73.17 & 100.00 & 86.42 & 62.35 \\
    & BF & 99.35 & 12.18 & 74.36 & 98.03 & 62.75 & 81.70 \\
    & BM & 98.64 & 23.03 & 95.39 & 99.26 & 48.91 & 72.99 \\
    & IF & 98.67 & 47.33 & 93.33 & 98.67 & 21.33 & 94.67 \\
    & IM & 97.35 & 28.21 & 90.38 & 98.68 & 12.50 & 71.05 \\
    & WF & 100.00 & 96.34 & 85.37 & 100.00 & 93.21 & 85.19 \\
    & WM & 98.14 & 89.63 & 93.29 & 98.71 & 93.67 & 73.42 \\
\midrule
Subset100 & AF & 88.94 & 62.00 & 91.00 & 97.97 & 84.42 & 85.43 \\
          & AM & 94.50 & 41.00 & 93.50 & 100.00 & 85.13 & 84.62 \\
          & BF & 97.99 & 40.00 & 86.50 & 98.94 & 61.58 & 77.37 \\
          & BM & 93.50 & 66.00 & 98.00 & 98.37 & 53.80 & 89.67 \\
          & IF & 90.50 & 28.50 & 91.00 & 97.98 & 37.37 & 86.36 \\
          & IM & 96.00 & 43.50 & 96.50 & 98.97 & 20.51 & 86.15 \\
          & WF & 96.50 & 82.50 & 91.00 & 97.96 & 86.80 & 86.80 \\
          & WM & 93.00 & 94.00 & 96.50 & 98.97 & 90.40 & 87.37 \\
\bottomrule
\end{tabular}
}
\end{table}

\begin{table}[t]
\centering
\caption{Subset100 source-folder-label preservation (\%). ArcFace OSR is
included to show the privacy--preservation operating region under a common
diagnostic. StyleGAN rows are the layer-inheritance baselines used in the
two-dataset verifier evaluations.}
\label{tab:compact-source-label-preservation}
\begin{tabular}{lrrr}
\toprule
Method/setting & Race & Gender & ArcFace OSR \\
\midrule
DeepPrivacy2 & 57.19 & 90.00 & 93.87 \\
CIAGAN & 42.73 & 84.39 & 98.65 \\
StyleGAN0--3 & 25.80 & 54.90 & 99.40 \\
StyleGAN0--4 & 26.10 & 58.90 & 99.20 \\
C3, $\Delta=28$ & 89.38 & 93.56 & 66.60 \\
C3, $\Delta=32$ & 87.50 & 93.19 & 68.24 \\
C3, $\Delta=32,\beta=4$ & 82.06 & 93.06 & 70.03 \\
\bottomrule
\end{tabular}
\end{table}

The two unconstrained StyleGAN baselines preserve source race for only
25.8--26.1\% of images. Their race gaps are 64.5--65.5 points, with White
groups near 67--70\% but Indian and Black groups mostly below 9\%. Gender
preservation is higher but still uneven: its range grows from 21 points for
StyleGAN0--3 to 27 for StyleGAN0--4. The corresponding auxiliary-seed
agreement is much higher (84.2--86.6\% for race and 88.9--92.9\% for gender),
which supports the demographic-inheritance interpretation rather than random
attribute noise. C3 retains source race and gender substantially more often,
although its race range increases from 12.5 points at $\Delta=28$ to 25.5
points with vertical push. This agrees qualitatively with the paired fairness
result: stronger identity suppression can increase demographic disparity even
when the average gender rate remains stable.

\begin{table*}[t]
\centering
\caption{Subset100 source-folder-label preservation by intersectional group
(\%). Each cell is race/gender agreement with the source folder label. This
secondary diagnostic permits the StyleGAN layer-inheritance baselines to be
examined, but it is not interchangeable with paired preservation in
Table~\ref{tab:paired-rg-subgroups}.}
\label{tab:source-rg-subgroups}
\begin{tabular}{lrrrrrrrrr}
\toprule
Method/setting & AF & AM & BF & BM & IF & IM & WF & WM & Macro \\
\midrule
StyleGAN0--3
 & 22.0/66.0 & 23.5/54.0 & 7.5/60.0 & 7.5/45.0
 & 4.0/58.0 & 4.5/52.0 & 68.5/58.0 & 68.5/46.5
 & 25.8/54.9 \\
StyleGAN0--4
 & 24.0/72.0 & 24.0/57.5 & 6.5/65.5 & 8.0/48.5
 & 4.0/68.5 & 5.5/50.5 & 69.5/63.5 & 67.0/45.0
 & 26.1/58.9 \\
C3, $\Delta=28$
 & 95.5/95.0 & 87.5/96.0 & 86.5/85.5 & 92.5/95.5
 & 83.0/92.0 & 83.5/93.5 & 93.0/95.5 & 93.5/95.5
 & 89.4/93.6 \\
C3, $\Delta=32$
 & 93.5/95.0 & 84.0/95.5 & 84.5/84.5 & 92.5/95.0
 & 81.0/92.0 & 79.5/93.0 & 92.0/95.0 & 93.0/95.5
 & 87.5/93.2 \\
C3, $\Delta=32,\beta=4$
 & 89.5/93.0 & 78.5/97.0 & 79.5/84.0 & 87.0/93.5
 & 67.5/91.5 & 69.5/96.5 & 92.0/93.5 & 93.0/95.5
 & 82.1/93.1 \\
\bottomrule
\end{tabular}
\end{table*}

\subsection{Development-only verifier sensitivity and rank agreement}
\label{app:development-verifier-details}

Table~\ref{tab:app-c3-sensitivity} preserves the earlier C3 development sweep
in compact form. Face++ and ArcFace use different score scales and thresholds,
so only within-verifier trends are interpreted. Both show that stronger edits
and vertical push generally increase OSR.

\begin{table}[h]
\centering
\caption{Subset100 C3 development sweep: overall OSR (\%). A dash denotes a
setting not evaluated for that verifier in the reported sweep.}
\label{tab:app-c3-sensitivity}
\begin{tabular}{lrr}
\toprule
Setting & Face++ & ArcFace \\
\midrule
$\Delta=24$ & -- & 65.40 \\
$\Delta=24,\beta=1$ & 78 & 67.99 \\
$\Delta=24,\beta=2$ & 87 & 72.28 \\
$\Delta=24,\beta=4$ & 96 & -- \\
$\Delta=28$ & -- & 66.64 \\
$\Delta=28,\beta=1$ & 78 & -- \\
$\Delta=28,\beta=2$ & 87 & -- \\
$\Delta=28,\beta=4$ & 98 & -- \\
$\Delta=32$ & -- & 68.34 \\
$\Delta=32,\beta=1$ & 75 & -- \\
$\Delta=32,\beta=2$ & 87 & -- \\
$\Delta=32,\beta=4$ & 98 & -- \\
$\Delta=36$ & -- & 70.66 \\
$\Delta=36,\beta=1$ & 84 & 70.96 \\
$\Delta=36,\beta=2$ & 92 & 75.23 \\
$\Delta=36,\beta=4$ & 99 & -- \\
\bottomrule
\end{tabular}
\end{table}

Recognizer-only baselines place unmodified same-identity pairs near 12\% OSR,
within-demographic impostors near 93--94\% TNR, and ArcFace cross-demographic
impostors near 99.5\% TNR. Rank agreement with the within-demographic baseline
is mostly low or negative for constrained Face++ edits
($\tau_b\in[-0.444,\allowbreak 0.389]$), mixed for constrained ArcFace edits
($[-0.214,\allowbreak 0.500]$), and weakly positive for ArcFace StyleGAN
baselines ($[0.255,\allowbreak 0.322]$). These comparisons are descriptive.

\begin{table}[h]
\centering
\caption{Summary of Subset100 row-wise OSR--TNR rank agreement.}
\label{tab:osr-tnr-rank-summary}
\small
\setlength{\tabcolsep}{3pt}
\resizebox{\columnwidth}{!}{%
\begin{tabular}{lcccl}
\toprule
Source & Verifier & Rows & $\tau_b$ range & Main reading \\
\midrule
C3 development sweep & Face++ & 12 & $[-0.444,0.389]$ & mostly low/negative \\
C3 development sweep & ArcFace & 8 & $[-0.214,0.500]$ & mixed; some moderate \\
StyleGAN0--$K$ & ArcFace & 4 & $[0.255,0.322]$ & weak positive; saturated \\
\bottomrule
\end{tabular}}
\end{table}

\begin{table}[h]
\centering
\caption{Compact preservation-fairness summary from the Subset100 development
analysis. Range is the best--worst subgroup gap in percentage points; AB is
Average Bias at $\epsilon_0=0.1$.}
\label{tab:app-fairness-summary}
\scriptsize
\resizebox{\columnwidth}{!}{%
\begin{tabular}{lccc}
\toprule
Method/attribute & Range pattern & AB@$0.1$ pattern & Main bottleneck \\
\midrule
StyleGAN gender & 16--27 & 21.4--53.6 & seed-driven drift \\
StyleGAN race & 64.5--71.0 & 71.4 & non-White drift \\
Constrained gender & 4--16 & mostly 0; high for strongest edits & vertical push \\
Constrained race & 23--44.5 & 57.1--78.6 & IF/IM preservation \\
\bottomrule
\end{tabular}}
\end{table}


\begin{table*}[t]
\centering
\caption{Amazon Rekognition cross-photo same-identity obfuscation success at
$T=80$ by intersectional demographic group (\%). Each cell is BFW/Subset100
and is conditioned on a valid comparison.}
\label{tab:rekognition-subgroup-methods}
\scriptsize
\setlength{\tabcolsep}{3.2pt}
\resizebox{\textwidth}{!}{%
\begin{tabular}{lrrrrrrrrr}
\toprule
Method/setting & AF & AM & BF & BM & IF & IM & WF & WM & Macro \\
\midrule
DeepPrivacy2
 & 100.0/100.0 & 100.0/100.0 & 100.0/100.0 & 100.0/100.0
 & 100.0/100.0 & 100.0/100.0 & 100.0/100.0 & 100.0/100.0
 & 100.0/100.0 \\
CIAGAN
 & 100.0/100.0 & 100.0/100.0 & 100.0/99.5 & 99.3/100.0
 & 100.0/100.0 & 100.0/100.0 & 100.0/100.0 & 99.4/100.0
 & 99.8/99.9 \\
StyleGAN0--3
 & 100.0/100.0 & 100.0/100.0 & 100.0/100.0 & 100.0/100.0
 & 100.0/100.0 & 100.0/100.0 & 100.0/100.0 & 100.0/100.0
 & 100.0/100.0 \\
StyleGAN0--4
 & 100.0/100.0 & 100.0/100.0 & 100.0/100.0 & 100.0/100.0
 & 100.0/100.0 & 100.0/100.0 & 100.0/100.0 & 100.0/100.0
 & 100.0/100.0 \\
C3, $\Delta=28$
 & 96.8/97.5 & 96.3/91.0 & 96.8/95.0 & 100.0/97.0
 & 97.3/96.0 & 98.7/94.5 & 99.4/96.0 & 98.8/94.5
 & 98.0/95.2 \\
C3, $\Delta=32$
 & 97.4/97.5 & 96.3/92.0 & 96.8/95.0 & 100.0/98.5
 & 99.3/96.5 & 98.7/95.5 & 99.4/96.0 & 98.8/96.0
 & 98.3/95.9 \\
C3, $\Delta=32,\beta=4$
 & 98.1/98.0 & 96.9/93.5 & 98.1/96.0 & 100.0/96.5
 & 99.3/98.5 & 98.1/96.5 & 99.4/97.0 & 99.4/96.0
 & 98.7/96.5 \\
\bottomrule
\end{tabular}}
\end{table*}

\subsection{Amazon Rekognition threshold and failure audit}
\label{app:rekognition-details}

Table~\ref{tab:app-rek-threshold-sweep} applies alternative thresholds to the
same cached similarity scores. DP2 and both StyleGAN baselines are at 100\%
for every shown threshold. CIAGAN is also nearly saturated. The C3 ordering is
stable, but discrimination decreases as the threshold rises.

\begin{table}[t]
\centering
\caption{Amazon Rekognition macro OSR (\%) under offline threshold sweeps.
Coverage is unchanged across thresholds and is reported in the main table.}
\label{tab:app-rek-threshold-sweep}
 \resizebox{\columnwidth}{!}{%
\begin{tabular}{llrrrrr}
\toprule
Dataset & Method/setting & $T=70$ & $T=80$ & $T=90$ & $T=95$ & $T=99$ \\
\midrule
BFW & DeepPrivacy2 & 100.00 & 100.00 & 100.00 & 100.00 & 100.00 \\
    & CIAGAN & 99.67 & 99.83 & 99.91 & 100.00 & 100.00 \\
    & StyleGAN0--3/0--4 & 100.00 & 100.00 & 100.00 & 100.00 & 100.00 \\
    & C3, $\Delta=28$ & 96.24 & 98.01 & 99.36 & 99.76 & 100.00 \\
    & C3, $\Delta=32$ & 97.21 & 98.34 & 99.36 & 99.68 & 100.00 \\
    & C3, $\Delta=32,\beta=4$ & 98.02 & 98.66 & 99.36 & 99.68 & 100.00 \\
\midrule
Subset100 & DeepPrivacy2 & 100.00 & 100.00 & 100.00 & 100.00 & 100.00 \\
          & CIAGAN & 99.87 & 99.93 & 100.00 & 100.00 & 100.00 \\
          & StyleGAN0--3/0--4 & 100.00 & 100.00 & 100.00 & 100.00 & 100.00 \\
          & C3, $\Delta=28$ & 92.36 & 95.18 & 98.06 & 99.00 & 100.00 \\
          & C3, $\Delta=32$ & 92.93 & 95.87 & 98.31 & 99.12 & 100.00 \\
          & C3, $\Delta=32,\beta=4$ & 94.37 & 96.50 & 98.37 & 99.62 & 100.00 \\
\bottomrule
\end{tabular}
}
\end{table}

\begin{table}[t]
\centering
\caption{Amazon Rekognition C3 OSR by demographic group at $T=80$ (\%).}
\label{tab:app-rek-c3-subgroups}
 \resizebox{\columnwidth}{!}{%
\begin{tabular}{llrrrrrrrr}
\toprule
Dataset & Setting & AF & AM & BF & BM & IF & IM & WF & WM \\
\midrule
BFW & $\Delta=28$ & 96.79 & 96.30 & 96.77 & 100.00 & 97.33 & 98.71 & 99.39 & 98.78 \\
    & $\Delta=32$ & 97.44 & 96.30 & 96.79 & 100.00 & 99.33 & 98.71 & 99.39 & 98.78 \\
    & $\Delta=32,\beta=4$ & 98.08 & 96.91 & 98.08 & 100.00 & 99.33 & 98.06 & 99.39 & 99.39 \\
\midrule
Subset100 & $\Delta=28$ & 97.50 & 91.00 & 94.97 & 96.98 & 96.00 & 94.47 & 96.00 & 94.50 \\
          & $\Delta=32$ & 97.50 & 92.00 & 94.97 & 98.49 & 96.50 & 95.50 & 96.00 & 96.00 \\
          & $\Delta=32,\beta=4$ & 98.00 & 93.50 & 95.98 & 96.48 & 98.50 & 96.50 & 97.00 & 96.00 \\
\bottomrule
\end{tabular}
}
\end{table}

After overlap screening, the completed run contains 20,034 intended comparisons,
19,953 matched output paths, and 19,910 valid API comparisons. CIAGAN accounts
for all 81 missing outputs. Of 43 permanent API errors, 34 occur on BFW and nine
on Subset100; 20 of the 34 BFW errors occur in the Black-male group. This concentration is a
reason to report subgroup coverage and not assume that failures are random.


\subsection{Identity audit, repeated-release linkability, and adaptation}
\label{app:attack-details}

The initial BFW cohort contained 656 identities. The cross-dataset audit
compared centroids for all 800 Subset100 identities and the 655 BFW identities
with valid source embeddings. Of 524,000 comparisons, 37
exceeded cosine similarity 0.60 and were manually reviewed: 16 were marked
confirmed, 12 uncertain, and nine not overlapping. Confirmed and uncertain rows
corresponded to 25 unique BFW identities, all excluded before the following
analyses. The exclusions by group were AF 4, AM 0, BF 4, BM 6, IF 7, IM 4,
WF 0, and WM 0, leaving 631 identities. One retained validation identity lacked
a usable source centroid and was not assessable by this screen; all held-out
test identities were screened. We therefore describe the cohort as
overlap-screened with conservative exclusions, not as formally proven
identity-disjoint.

Repeated-release evaluation uses two distinct photographs per identity.
Each photograph is transformed once; because the C3 proposal is
seeded by the photograph's relative path, the two outputs use distinct but
deterministic path-derived proposals. The genuine comparison is between these
two separately transformed photographs. We do not generate multiple randomized
transformations of the same photograph, so the reported result concerns
cross-photo repeated exposure rather than stochastic rerendering of one frame.

\begin{table}[h]
\centering
\caption{Additional obfuscated--obfuscated ArcFace linkability metrics.
Link/Cov. gives fixed-threshold linkability and valid-pair coverage (\%). AUC
closer to 0.5 and EER closer to 50\% indicate weaker identity discrimination.}
\label{tab:app-linkability-detail}
\small
\setlength{\tabcolsep}{3.2pt}
\resizebox{\linewidth}{!}{%
\begin{tabular}{lrrrrrrrr}
\toprule
& \multicolumn{4}{c}{Subset100} & \multicolumn{4}{c}{BFW, overlap-screened} \\
\cmidrule(lr){2-5}\cmidrule(lr){6-9}
Method & Link & Cov. & AUC & EER & Link & Cov. & AUC & EER \\
\midrule
Original             & 87.6 & 100.0 & 0.9643 & 9.85 & 90.3 & 98.3 & 0.9637 & 9.33 \\
DeepPrivacy2         & 27.8 & 99.8  & 0.6373 & 40.58 & 19.7 & 98.1 & 0.5828 & 44.72 \\
CIAGAN               & 68.0 & 94.0  & 0.7667 & 30.05 & 74.3 & 94.3 & 0.7896 & 28.24 \\
C3, $\Delta=28$      & 31.1 & 99.0  & 0.7055 & 35.23 & 26.3 & 97.5 & 0.6704 & 36.56 \\
C3, $\Delta=32$      & 29.1 & 98.9  & 0.6979 & 35.52 & 25.4 & 96.8 & 0.6689 & 37.63 \\
C3, $\Delta=32,\beta=4$ & 31.7 & 98.5 & 0.6926 & 36.29 & 23.1 & 95.6 & 0.6518 & 39.48 \\
StyleGAN0--3         & 3.3 & 99.8   & 0.5263 & 48.64 & 3.8 & 99.8 & 0.5198 & 48.10 \\
StyleGAN0--4         & 6.1 & 99.8   & 0.5662 & 44.99 & 8.1 & 100.0 & 0.5636 & 46.14 \\
\bottomrule
\end{tabular}
}
\end{table}

For C3, subgroup unlinkability ranges from 51.5--85.9\% on Subset100 and
59.0--87.3\% on BFW across the three settings. Overall pair coverage is high,
but Black-male coverage is lowest: 91.0--95.0\% on Subset100 and
86.8--90.8\% on BFW. CIAGAN coverage is about 94\% overall and reaches 80.3\%
for Black males on BFW. Subgroup rates are therefore conditional on successful
face detection and should not be read as uniform privacy guarantees.

For the adaptive experiment, the 631 retained BFW identities are ordered
within group and split into 360 training identities (45 per group), 120
validation identities (15 per group), 120 held-out test identities (15 per
group), and 31 unused identities. The same split is used for every method and
pairing scenario. In the source--obfuscated scenario, each identity contributes
two genuine cross-photo directions; different identities within a demographic
form ordered impostor identity pairs, with all four edited/clean photograph
combinations. In the obfuscated--obfuscated scenario, each identity contributes
one genuine edited/edited pair; different identities within a demographic form
unordered impostor identity pairs, again with all four photograph combinations.
Training negatives are sampled deterministically without replacement at ten per
valid genuine pair; all valid validation and test impostors are retained.

\begin{table*}[t]
\centering
\caption{Exact valid genuine/impostor pair counts used in the limited-adaptive
experiment after method-specific embedding failures. Training impostors are the
deterministic 10:1 sample; validation and test include all valid impostors.
S--O denotes source--obfuscated and O--O obfuscated--obfuscated.}
\label{tab:app-adaptive-pair-counts}
\begin{tabular}{lrrrrrr}
\toprule
& \multicolumn{3}{c}{S--O genuine/impostor} &
\multicolumn{3}{c}{O--O genuine/impostor} \\
\cmidrule(lr){2-4}\cmidrule(lr){5-7}
Method & Train & Validation & Test & Train & Validation & Test \\
\midrule
DeepPrivacy2 & 702/7,020 & 236/6,552 & 240/6,720 & 351/3,510 & 117/3,248 & 120/3,360 \\
CIAGAN & 688/6,880 & 228/6,386 & 236/6,608 & 338/3,380 & 111/3,089 & 116/3,249 \\
C3, $\Delta=28$ & 703/7,030 & 233/6,524 & 237/6,636 & 352/3,520 & 116/3,225 & 117/3,277 \\
C3, $\Delta=32$ & 703/7,030 & 231/6,468 & 236/6,608 & 351/3,510 & 114/3,173 & 116/3,249 \\
C3, $\Delta=32,\beta=4$ & 698/6,980 & 229/6,414 & 236/6,608 & 347/3,470 & 111/3,115 & 116/3,249 \\
StyleGAN0--3 & 711/7,110 & 238/6,664 & 239/6,692 & 360/3,600 & 120/3,360 & 119/3,332 \\
StyleGAN0--4 & 711/7,110 & 238/6,664 & 240/6,720 & 360/3,600 & 120/3,360 & 120/3,360 \\
\bottomrule
\end{tabular}
\end{table*}

Before embedding failures, the source--obfuscated split contains 720 genuine
and 63,360 possible impostor pairs for training and 240/6,720 for each of
validation and test. The obfuscated--obfuscated counts are 360/31,680 for
training and 120/3,360 for each of validation and test. With complete coverage,
training therefore uses 7,200 and 3,600 sampled impostors, respectively.
Table~\ref{tab:app-adaptive-pair-counts} reports the exact valid pairs after
method-specific embedding failures.

For each method and scenario, the adaptive regularization is selected by
maximizing validation AUC, with lower validation EER and then stronger
regularization used as tie-breaks. For both frozen and adaptive scores, let
$q$ be the empirical 0.99 quantile of validation-impostor scores computed with
the ``higher'' order-statistic rule. We set the acceptance threshold to the
next representable value above $q$ and accept scores greater than or equal to
that threshold. Frozen-cosine scores are compared in double precision, yielding
validation FMRs of 0.971--0.998\%. Adaptive-head scores are stored in single
precision, so the threshold comparison can round back to the boundary score;
this admits exactly one additional validation impostor in each method--scenario
case and yields FMRs of 1.002--1.027\%. Table~\ref{tab:app-adaptive-detail}
reports the selected regularization and held-out adaptive results, and
Table~\ref{tab:app-adaptive-fmr} reports the achieved held-out FMRs.

\begin{table}[h]
\centering
\caption{Held-out limited-adaptive BFW results. Each result is AUC (unitless) /
OSR (\%) at the validation-selected 1\% false-match-rate threshold; Cov. is positive-pair
coverage. $\lambda$ is the validation-selected $\ell_2$ regularization.}
\label{tab:app-adaptive-detail}
 \resizebox{\columnwidth}{!}{%
\begin{tabular}{lrrrrrr}
\toprule
& \multicolumn{3}{c}{Source--obfuscated} &
\multicolumn{3}{c}{Obfuscated--obfuscated} \\
\cmidrule(lr){2-4}\cmidrule(lr){5-7}
Method & $\lambda$ & AUC/OSR & Cov. & $\lambda$ & AUC/OSR & Cov. \\
\midrule
DeepPrivacy2         & 10  & 0.534/99.2 & 100.0 & 10  & 0.557/100.0 & 100.0 \\
CIAGAN               & 10  & 0.581/97.0 & 98.3  & 1   & 0.815/83.6  & 96.7 \\
C3, $\Delta=28$      & 1   & 0.726/94.9 & 98.8  & 10  & 0.643/96.6  & 97.5 \\
C3, $\Delta=32$      & 10  & 0.716/93.2 & 98.3  & 10  & 0.633/97.4  & 96.7 \\
C3, $\Delta=32,\beta=4$ & 10 & 0.723/94.5 & 98.3 & 10 & 0.617/98.3 & 96.7 \\
StyleGAN0--3         & 10  & 0.496/97.9 & 99.6  & 0.1 & 0.485/99.2  & 99.2 \\
StyleGAN0--4         & 1   & 0.529/97.9 & 100.0 & 10  & 0.545/98.3  & 100.0 \\
\bottomrule
\end{tabular}
}
\end{table}

\begin{table}[t]
\centering
\caption{Achieved held-out false-match rates (\%) at the validation-selected
operating points. F/A denotes the frozen-cosine/adaptive-head result.}
\label{tab:app-adaptive-fmr}
\begin{tabular}{lrr}
\toprule
Method & Source-- & Obfuscated-- \\
 & obfuscated F/A & obfuscated F/A \\
\midrule
DeepPrivacy2 & 0.655/0.923 & 0.327/0.298 \\
CIAGAN & 0.651/0.681 & 1.662/1.293 \\
C3, $\Delta=28$ & 0.738/0.633 & 1.282/1.343 \\
C3, $\Delta=32$ & 0.666/0.666 & 1.262/1.262 \\
C3, $\Delta=32,\beta=4$ & 0.605/0.499 & 1.170/1.170 \\
StyleGAN0--3 & 1.181/1.195 & 0.660/0.570 \\
StyleGAN0--4 & 0.595/1.071 & 0.774/1.369 \\
\bottomrule
\end{tabular}
\end{table}

Because each subgroup contains only about 14--30 valid positive test pairs,
adaptive subgroup gaps are descriptive. Across the C3 settings, source--obfuscated
OSR gaps range from 13.3--20.0 points and obfuscated--obfuscated gaps from
7.1--20.0 points. The experiment supports robustness to a frozen-backbone
linear adaptation, not unrestricted end-to-end retraining.

\clearpage
\end{document}